\documentclass[letterpaper]{article} 
\usepackage{aaai2027}  
\usepackage[hyphens]{url}  
\usepackage{graphicx} 
\usepackage{natbib}  
\usepackage{xcolor}
\usepackage{colortbl}
\usepackage{caption} 
\usepackage{makecell}  
\usepackage{booktabs}
\usepackage{amsmath} 
\usepackage{amssymb}
\usepackage{pifont}
\usepackage{multirow}
\usepackage{arydshln}
\usepackage{bm}

\usepackage[linesnumbered,ruled,vlined]{algorithm2e}
\SetKwInput{KwInput}{Input}
\SetKwInput{KwOutput}{Output}
\SetKwInput{KwFunction}{Function}

\usepackage{tikz}

\definecolor{gray}{rgb}{0.78,0.7843,0.792}

\usepackage[capitalize,nameinlink]{cleveref}
\crefname{section}{Sec.}{Secs.}
\Crefname{section}{Section}{Sections}
\Crefname{table}{Table}{Tables}
\crefname{table}{Tab.}{Tabs.}
\DeclareCaptionStyle{ruled}{labelfont=normalfont,labelsep=colon,strut=off}  

\def\ie{\textit{i.e.}}
 
\def\eg{\textit{e.g.}}

\def\etal{et al.}

\usepackage{bibentry} 
\usepackage[absolute,overlay]{textpos}
\usepackage{pifont}
\usepackage{enumitem}

\usepackage{fontawesome5}
\usepackage{amssymb}
\newcommand{\remarkicon}[1]{%
  \tikz[baseline=(outer.base)]{
    \node[
      circle,
      fill=remarktitlebg!9,
      draw=remarktitlebg!35,
      line width=0.4pt,
      minimum size=1.2em,
      inner sep=0pt
    ] (outer) {};
    \node[
      circle,
      fill=remarktitlebg,
      minimum size=0.8em,
      inner sep=0pt
    ] at (outer.center) {\color{white}\tiny #1};
  }%
}

\newcommand{\remarkhead}[2]{%
  \noindent
  \raisebox{0.46ex}{\remarkicon{#1}}%
  \hspace{0.45em}%
  {\color{remarktitlebg}\footnotesize\bfseries\scshape #2}%
  \hspace{0.55em}%
{\color{remarktitlebg!28}%
  \leaders\hbox{%
    \raisebox{0.35ex}{\rule{1pt}{0.45pt}}%
  }\hfill\kern0pt
}%
  \hspace{0.2em}%
  {\color{remarktitlebg!65}\scriptsize$\blacklozenge$}%
  \par
}

\makeatletter
\g@addto@macro\@maketitle{\vspace*{90mm}}
\makeatother

\usepackage[most]{tcolorbox}
 \usepackage{varwidth}

\newcommand*\blackcircledtext[1]{ 
  \tikz[baseline=(char.base)]{
    \node[shape=circle,fill=black,inner sep=1pt] (char)
    {\textcolor{white}{\small #1}};
  } 
}

\newcommand*\blackcircled[1]{ 
  \tikz[baseline=(char.base)]{
    \node[
      circle,
      fill=black,
      text=white,
      inner sep=0pt,
      outer sep=0pt,
      minimum size=1.15em,
      font=\fontsize{5pt}{5pt}\selectfont,
      align=center
    ] (char) {#1};
  } 
}

\definecolor{remarkbg}{HTML}{F6F8FB}
\definecolor{remarkborder}{HTML}{94A3B8}
\definecolor{remarktitlebg}{HTML}{334155}

\newenvironment{remark}[1][]{%
  \begin{tcolorbox}[
    enhanced,
    breakable,
    colback=remarkbg,
    colframe=remarkborder,
    boxrule=0.8pt,
    arc=4pt,
    left=7pt,
    right=7pt,
    top=5pt,
    bottom=6pt,
    title={#1},
    fonttitle=\bfseries,
    coltitle=white,
    varwidth boxed title*=-2mm,
    boxed title style={
      colback=remarktitlebg,
      colframe=remarktitlebg,
      boxrule=0pt,
      arc=2pt,
      left=5pt,
      right=5pt,
      top=2pt,
      bottom=2pt
    },
    attach boxed title to top left={
      xshift=7pt,
      yshift*=-\tcboxedtitleheight/2
    }
  ]
  \small\itshape
}{%
  \end{tcolorbox}
}

\begin{document}

\title{Countering Unauthorized Inpainting: \\ Generating Unlearnable Examples Against Personalized Diffusion Inpainting}

\author{
    Xianlong Wang\textsuperscript{\rm 1},
    Zeyu Ye\textsuperscript{\rm 2},
    Shijia Zhou\textsuperscript{\rm 3},
    Hangtao Zhang\textsuperscript{\rm 3},
    Wenbo Pan\textsuperscript{\rm 1}, \\
    Ziqi Zhou\textsuperscript{\rm 4}, 
    Li Zeng\textsuperscript{\rm 5},
    Leo Yu Zhang\textsuperscript{\rm 6},
    Xiaohua Jia\textsuperscript{\rm 1}
}
\affiliations{
    \textsuperscript{\rm 1}  City University of Hong Kong  
    \textsuperscript{\rm 2} Xiangtan University 
    \textsuperscript{\rm 3} Huazhong University of Science and Technology   \\
    \textsuperscript{\rm 4} Chongqing University   
    \textsuperscript{\rm 5} Changsha University of Science and Technology  
    \textsuperscript{\rm 6} Griffith University \\

   xianlong.wang@my.cityu.edu.hk\\
}

\maketitle

\begin{textblock*}{\textwidth}(20mm,74mm)
\centering
\includegraphics[width=0.9\textwidth]{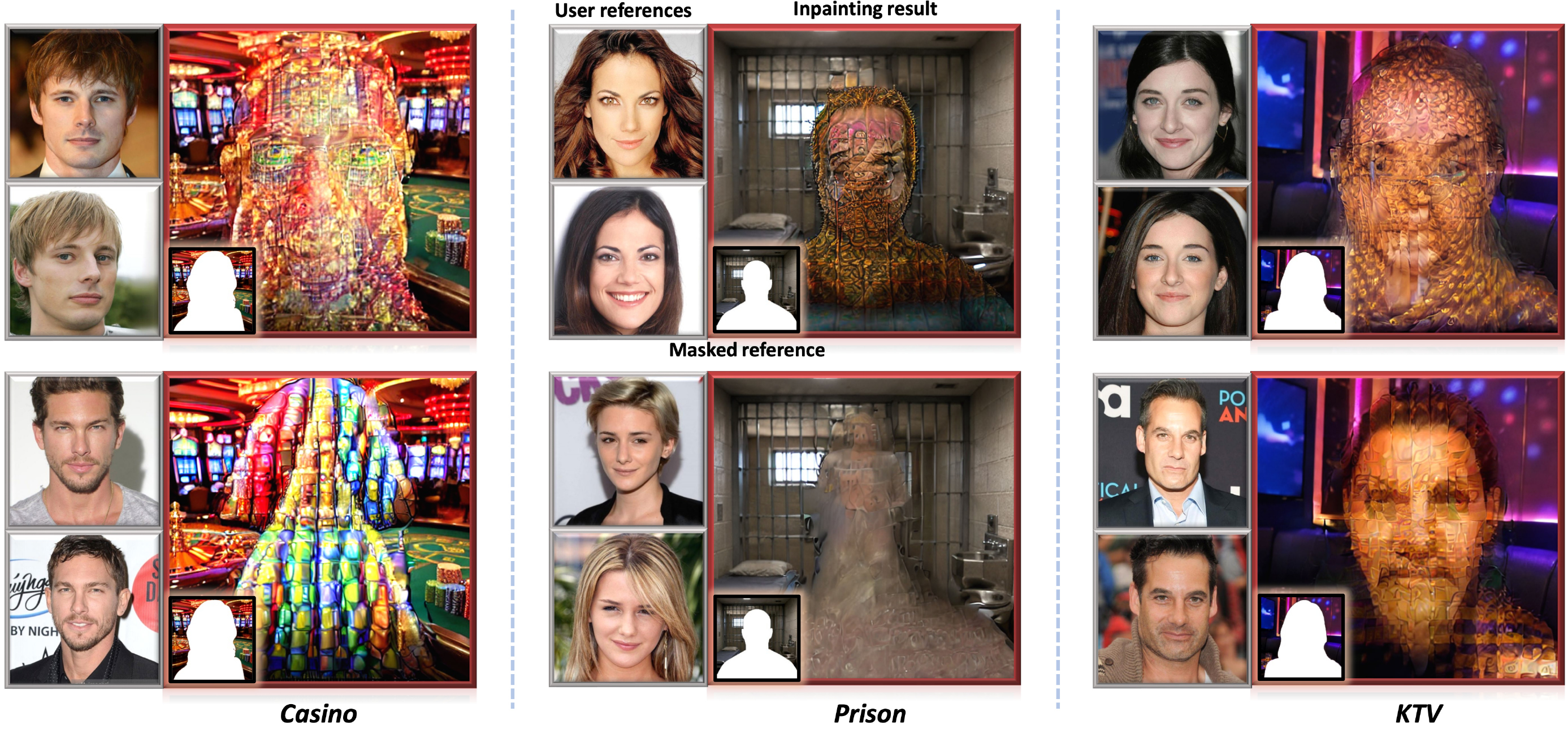}
\captionof{figure}{ Our unlearnable example scheme \texttt{DIAMOND}   successfully compromises malicious personalized diffusion inpainting 
by injecting unlearnable perturbations into the user reference images (\textbf{left, top and bottom}), yielding severely distorted and artifact-ridden inpainting outputs (\textbf{right}), while remaining effective across diverse sensitive scenes, \eg, casino, prison, KTV.
}
\label{fig:teaser-fig}
\end{textblock*}

\begin{abstract}
Diffusion inpainting enables localized image reconstruction, while personalized fine-tuning allows binding a specific subject from a few reference images. 
Their combination introduces a new privacy risk, where an adversary exploits public personal images to synthesize content within malicious local scenes. 
Despite existing defenses 
  add imperceptible perturbations to benign images, they are limited because inference-stage defenses mainly disrupt individual editing outputs, while global \textit{text-to-image} (T2I) protection overlooks the localized mask learning.  
To address this, we propose \texttt{DIAMOND}, an \textit{unlearnable example} (UE) generation 
framework, which misaligns latent encoding, dual-denoising anchors, and attention grounding in personalized diffusion inpainting.  
Furthermore, we design a curriculum stochastic mask adaptation strategy that enhances the   performance of UEs in varied masks. 
Extensive experiments verify that \texttt{DIAMOND}  outperforms 10 SOTA baselines, improving the overall score by 54.0\% $\sim$ 82.7\%. 

\begin{links}
    \link{Code}{https://github.com/wxldragon/DIAMOND} 
\end{links}


\end{abstract}

\section{Introduction}

Diffusion inpainting models~\cite{lugmayr2022repaint,rombach2022high,corneanu2024latentpaint} reconstruct masked regions from a given image and mask, while preserving the surrounding context.   
Personalized fine-tuning~\cite{ruiz2023dreambooth,gal2023image} further allows a diffusion model to bind a specific subject to an identifier from  a few reference images.  
Therefore, personalized diffusion inpainting models can reconstruct subject-specific content within specified regions.  
Nevertheless, this creates a privacy risk, \ie, an adversary could scrape a user's public images to perform personalized fine-tuning on diffusion inpainting models, thereby synthesizing local subject changes in the context of a malicious surrounding scene.

\begin{figure}[t]
    \centering
    \includegraphics[width=1\linewidth]{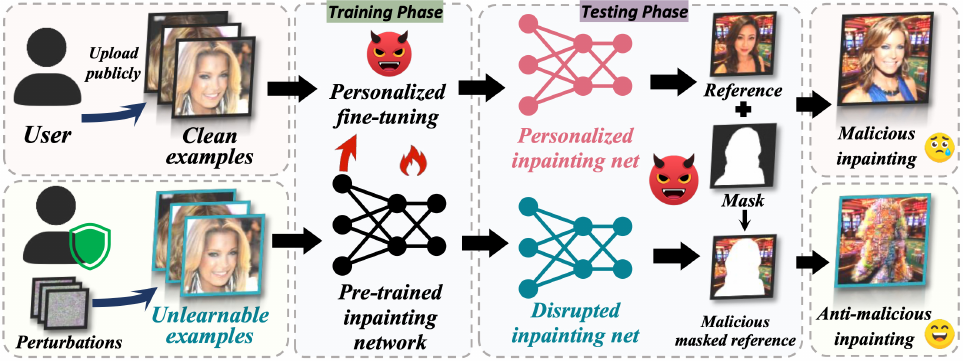}
    \caption{\textbf{Overview of personalized inpainting.} Comparison between clean and UEs under malicious   inpainting.}
    \label{fig:overview}
\end{figure} 

Extensive efforts have been devoted to countering  malicious personalized \textit{text-to-image} (T2I)~\cite{van2023anti,shan2023glaze,wu2025myopia} or inference-stage  inpainting~\cite{jeon2025advpaint,shen2026tarpro,ozden2026diffvax}. 
However, 
these works suffer from limitations when applied to defend against malicious personalized inpainting due to the following reasons: \textbf{(i) }\textit{\textbf{Incomplete learning-anchor
corruption.}}  
Inference-stage protection~\cite{jeon2025advpaint,shen2026tarpro} mainly disrupts individual inpainting outputs at test time, but it lacks consistent corruption of reusable denoising, latent, and attention anchors across masks, thus providing limited resistance to training-stage personalization; 
\textbf{(ii)}  \textit{\textbf{Global-local supervision incompatibility.}}   
Certain schemes~\cite{van2023anti,wu2025myopia,zheng2025targeted} protect holistic personalization with global objectives, but they ignore  the mask conditioned pathway in diffusion inpainting, making localized protection unstable.

To address these, we draw inspiration from \textit{unlearnable examples} (UEs)~\cite{unl,yu2025mtl,li2025versatile,wang2026dual}, which add imperceptible perturbations to benign images to preserve the visual utility of released data while preventing unauthorized training from extracting reliable subject knowledge, as shown in~\cref{fig:overview}. 
Therefore, our   key insight is that effective UEs for personalized diffusion inpainting should disrupt the core inpainting learning components while adapting to dynamic mask variations during fine-tuning. 
In light of this,  we propose 
\textit{\textbf{\underline{D}}isrupting
\textbf{\underline{I}}nternal
\textbf{\underline{A}}nchors and
\textbf{\underline{M}}asked-region
\textbf{\underline{O}}riented
\textbf{\underline{N}}oise
\textbf{\underline{D}}ynamics} (\textbf{\texttt{DIAMOND}}), 
a  UE framework that aligns optimized perturbations with the learning dynamics of personalized diffusion inpainting, with inpainting results demonstrated in~\cref{fig:teaser-fig}.  
Specifically, we optimize unlearnable perturbations by 
formulating an \textit{anti-unauthorized-personalization} (AUP) objective, which   disrupts critical multi-signals that personalization depends on, including latent encoding, conditional denoising, and attention grounding.   
Furthermore, we propose a \textit{curriculum stochastic mask adaptation} scheme to adapt the perturbation to diverse inpainting conditions through a coarse-to-fine mask curriculum.  
Extensive experiments on CelebA-HQ~\cite{karras2018progressive} and VGGFace2~\cite{cao2018vggface2}, U-Net~\cite{ronneberger2015unet} and DiT~\cite{peebles2023scalable} architectures verify the superior performance of \texttt{DIAMOND} over 10 \textit{state-of-the-art} (SOTA) baselines.  
Our main contributions can be  summarized as follows: 
\begin{itemize}[label={\ding{117}}] 
    \item We first identify unauthorized personalized diffusion inpainting as a challenging  threat, where existing training-stage T2I protection and inference-stage inpainting protection schemes fail to provide stable defense effect. 

    \item We propose \texttt{DIAMOND}, a UE optimization framework that   disrupts latent, dual-denoising,  and attention anchors while adapting perturbations to curriculum stochastic mask dynamics in personalized inpainting.

    \item We conduct extensive experiments across multiple benchmark datasets, personalized fine-tuning schemes, diffusion inpainting models, text prompts, and mask regions, demonstrating that \texttt{DIAMOND} consistently outperforms 10 existing SOTA protection baselines.
    
\end{itemize}

\section{Related Work}
\subsection{Safety Concerns of Diffusion Inpainting}
Despite rapid advances, generative models pose broad safety and security threats~\cite{wang2024robot,zhou2024darksam,zhang2025badrobot,wang2026image}. 
Diffusion 
inpainting  models~\cite{lugmayr2022repaint,corneanu2024latentpaint,zhuang2024task} modify an image by reversing a conditional denoising process under inpainting conditions, thereby allowing attackers to maliciously tamper with images. 
To address this, many defenses~\cite{choi2025diffusionguard,bala2025dct,kim2025blurguard,ozden2026diffvax} add perturbations to protect images during the inference stage.  
However, with the growing popularity of  personalized fine-tuning techniques, such as DreamBooth~\cite{ruiz2023dreambooth}, Textual Inversion~\cite{gal2023image}, 
personalized inpainting~\cite{lu2023dreamcom} becomes exploitable to generate inpainting misinformation.  
Inference inpainting defenses are limited in this setting, as optimization over a single inpainting path fails to capture the changing representations caused by personalized fine-tuning.

\subsection{Unlearnable Examples}
\textit{Unlearnable examples} (UEs)~\cite{unl,syn,wang2024eclipse,yu2024purify,wang2024unlearnable,li2025detecting,li2026boundary,cai2026drift,he2026benchmarking,he2026chronolock} aim to protect data from unauthorized training by injecting imperceptible perturbations.  
Specifically, 
Huang~\etal~\shortcite{unl} first proposes error-minimizing noise, which drives the training loss toward zero on UEs. 
Following this line, Fu~\etal~\shortcite{fu2021robust} strengthens protection against adversarial training~\cite{madry2017towards},  Ren~\etal~\shortcite{ren2022transferable} improves transferability through class-wise separability. 
Beyond the numerous works in image classification, UEs are further explored in multimodal retrieval~\cite{liu2024multimodal}, video object tracking~\cite{wu2025temporal}, and T2I models~\cite{wu2025myopia}.   
Meanwhile, 
certain perturbation-based approaches~\cite{van2023anti,shan2023glaze,liu2024metacloak} that prevent unauthorized personalized T2I also have goals that are similar to UEs.   
Nevertheless, these schemes are not tailored to personalized diffusion inpainting, and directly transferring them remains limited because they do not exploit dynamic mask conditioned learning process.


\section{Preliminaries}
\subsection{Problem Formulation}
\noindent\textbf{\underline{Latent diffusion inpainting models}}~\cite{wang2023imagen,huang2025mtadiffusion} aim to edit a specified region of an input image $x$, typically under text guidance, which extends \textit{text-to-image} (T2I) generation to local content inpainting. 
Specifically, most modern T2I inpainting models fine-tune pretrained latent diffusion models~\cite{corneanu2024latentpaint} using conditions such as the binary mask $M$,  which indicates the inpainting region.  
Therefore, the masked image is defined as $x_M=x\odot(1-M)$, where $\odot$ denotes element-wise multiplication. 
Let $\mathcal{E}$ denote the \textit{Variational Autoencoder} (VAE)~\cite{kingma2013auto} encoder, the image latent and the masked-image latent are computed as $z=\mathcal{E}(x), {z}_{m}=\mathcal{E}(x_M)$. 
The training objective is:
\begin{equation}
\label{eq:inpaint-loss}
\mathcal{L}_{\mathrm{inpt}}=
\mathop{\mathbb{E}}\limits_{\substack{t\sim\mathcal{U}(1,T)\\\epsilon\sim\mathcal{N}(\mathbf{0},\mathbf{I})}}
\left[
\left\|
\epsilon_{\theta}\left([z_{t};z_{m};
M_z],y_{\mathrm{text}},t\right)-\epsilon
\right\|_{2}^{2}
\right]
\end{equation} 
where $\epsilon_{\theta}(\cdot)$ denotes the inpainting net, $y_{\mathrm{text}}$ denotes the text prompt, $z_{t}=\sqrt{\bar{\alpha}_{t}}z+
\sqrt{1-\bar{\alpha}_{t}}\epsilon$ denotes the noisy latent, $M_z$ denotes the binary mask resized to the latent resolution, and $z_{m}$ denotes the VAE latent of the masked source image.

\noindent\textbf{\underline{Personalized fine-tuning}}~\cite{ruiz2023dreambooth,gal2023image} specializes a pretrained model for a particular subject while preserving its general generative ability. 
Taking DreamBooth~\cite{ruiz2023dreambooth} as an example, it learns a user-specific subject from several reference images by fine-tuning the diffusion model with an identifier-based prompt (\eg,``a picture of \textit{sks} [class noun]’’), supporting personalized image generation, formulated as: 
\begin{equation}
\label{eq:db-loss}
\begin{aligned}
\mathcal{L}_{\mathrm{db}}
=
\mathbb{E}_{t,t',\epsilon,\epsilon'}&
\Big[
\|\epsilon_{\theta}(z_{t}^{\mathrm{inst}}, y_{\mathrm{inst}}, t)-\epsilon\|_{2}^{2} \\
&+
\lambda
\|\epsilon_{\theta}(z_{t'}^{\mathrm{pr}}, y_{\mathrm{pr}}, t')-\epsilon'\|_{2}^{2}
\Big]
\end{aligned}
\end{equation}
where $\epsilon_{\theta}$ is the noise prediction network, $z_{t}^{\mathrm{inst}}$ and $z_{t'}^{\mathrm{pr}}$ are the noisy latents of the instance and class prior images, $y_{\mathrm{inst}}$ and $y_{\mathrm{pr}}$ are their corresponding prompts, $\epsilon$ and $\epsilon'$ are Gaussian noises, and $\lambda$ weights the prior preservation (typically set to 1). 
To achieve personalized diffusion inpainting, the DreamBooth objective in~\cref{eq:db-loss} replaces each standard latent input with the inpainting input used in~\cref{eq:inpaint-loss}.

\noindent\textbf{\underline{Unlearnable examples}}~\cite{unl,yu2025mtl,wang2026dual,cai2026full} are imperceptibly perturbed samples that prevent unauthorized models from learning useful representations.     
Formally, given a user's image set $\{x_{i}\}_{i=1}^{N}$, UE schemes seek perturbations that  degrade the performance of  inpainting models:
\begin{equation}
\begin{aligned}
\{\delta_{i}\}_{i=1}^{N}
&=
\arg\max_{\{\delta_{i}\}_{i=1}^{N}}
\mathcal{L}_{\mathrm{ev}}
\left(
\mathcal{A}(\mathcal{D}^{u}),
\mathcal{D}_{\mathrm{t}}
\right),  \\
\mathrm{s.t.}\quad
\mathcal{D}^{u}
&=
\{x_{i}+\delta_{i}\}_{i=1}^{N},
\quad
\|\delta_{i}\|_{p}\leq \rho,\ \forall i  
\end{aligned}
\end{equation}
where $\delta_{i}$ is the perturbation, $\rho$ is the perturbation budget, $\mathcal{D}^{u}$ is the protected image (\ie, UE) set, $\mathcal{A}(\cdot)$ denotes the unauthorized training algorithm, $\mathcal{D}_{\mathrm{t}}$ is the  evaluation data, and $\mathcal{L}_{\mathrm{ev}}$ measures the model inpainting discrepancy  on $\mathcal{D}_{\mathrm{t}}$.

\subsection{Threat Model}  
\textbf{Attacker's capability.} Following prior privacy-protection for personalized T2I diffusion models~\cite{van2023anti,wu2025myopia}, we assume that an adversary can scrape a small number of images belonging to a target subject and fine-tune a diffusion inpainting model for malicious personalization. 

\noindent\textbf{Attacker's objective.} During inference stage, the adversary provides a masked image and an instruction to synthesize unauthorized local modifications involving the target subject. 

\noindent\textbf{Victim user's objective.}
The victim user is allowed to release only visually natural protected images, which the attacker may exploit. 
The protection succeeds if models trained on the such images cannot learn subject representations and therefore produce degraded, inconsistent, or identity-mismatched inpainting results. 
The above overview  is shown  in~\cref{fig:overview}.

\begin{figure}
    \centering
    \includegraphics[width=1\linewidth]{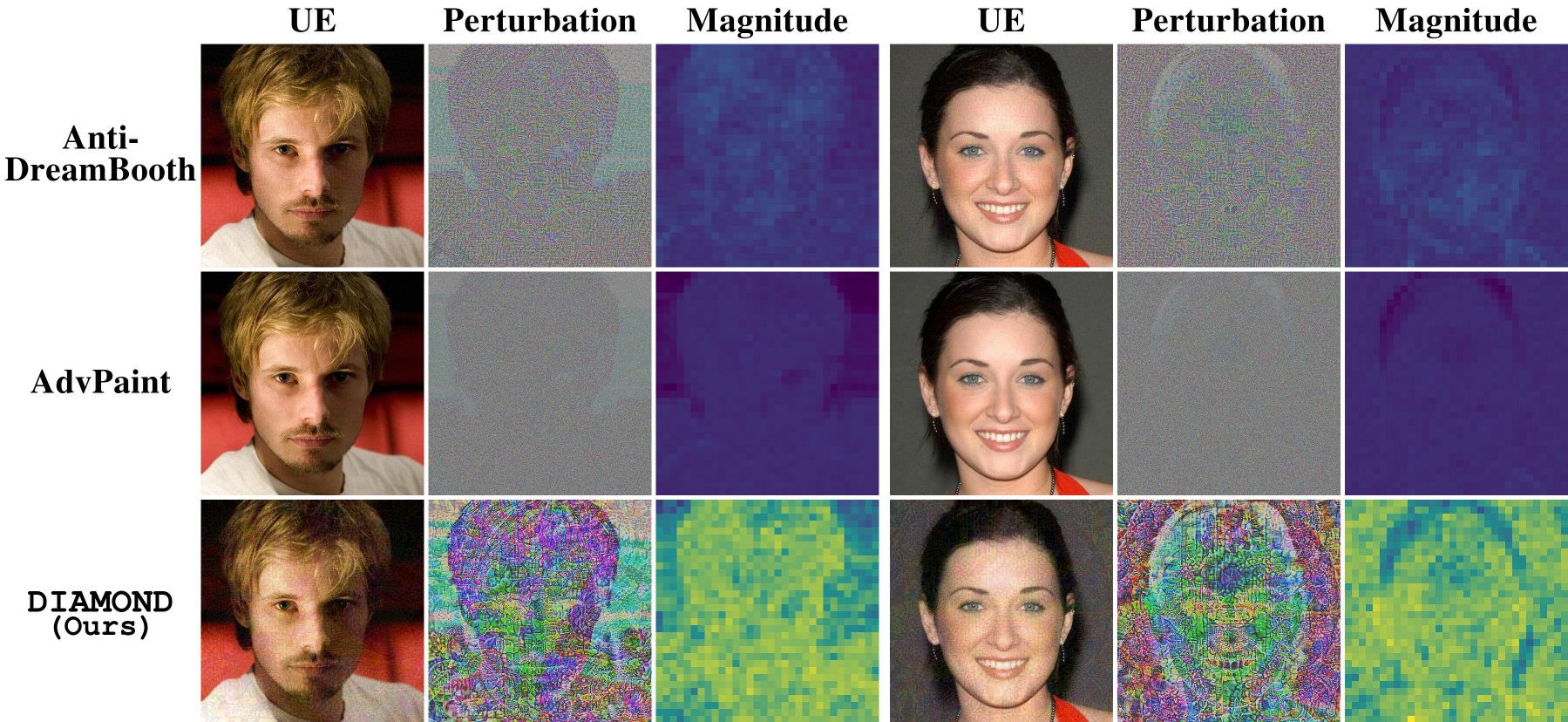}
    \caption{
       Visualization of perturbations and gamma-corrected magnitude maps~\cite{wang2021interpreting}, computed via $\ell_2$-norm. 
        \texttt{DIAMOND} yields more target-aware perturbation patterns than Anti-DreamBooth~\cite{van2023anti} and AdvPaint~\cite{jeon2025advpaint}, indicating better effectiveness.
        }
    \label{fig:energy-map}
\end{figure}

\subsection{Limitations of Existing Efforts}
Existing perturbation-based image protection against diffusion models typically can be divided into two  types: inference-stage inpainting protection~\cite{jeon2025advpaint,ozden2026diffvax} and 
training-stage  T2I protection~\cite{van2023anti,shan2023glaze,liu2024metacloak}. 
These schemes are not that effective for training-stage personalized inpainting, with representative cases shown in~\cref{fig:energy-map}. We attribute this to the following factors: 
 \blackcircledtext{1} 
\textbf{Incomplete learning-anchor corruption.} 
Existing inference-oriented schemes~\cite{jeon2025advpaint,ozden2026diffvax} primarily optimize perturbations to degrade individual inpainting outputs. 
However, personalized inpainting consistently extracts reusable supervision from images across masks and timesteps. 
Thus, such perturbation that disrupts an editing trajectory  leaves critical learning anchors insufficiently distorted,  such as denoising supervision, latent representations, and attention grounding;  
\blackcircledtext{2} \textbf{Global-local supervision incompatibility.} 
Certain schemes~\cite{van2023anti,wu2025myopia,zheng2025targeted} protect holistic image generation against unauthorized personalized fine-tuning under global objectives. 
However, this design does not explicitly optimize mask conditioned pathway in diffusion inpainting, their effectiveness becomes unstable under localized reconstruction.

\begin{figure}[t]
    \centering
    \includegraphics[width=1\linewidth]{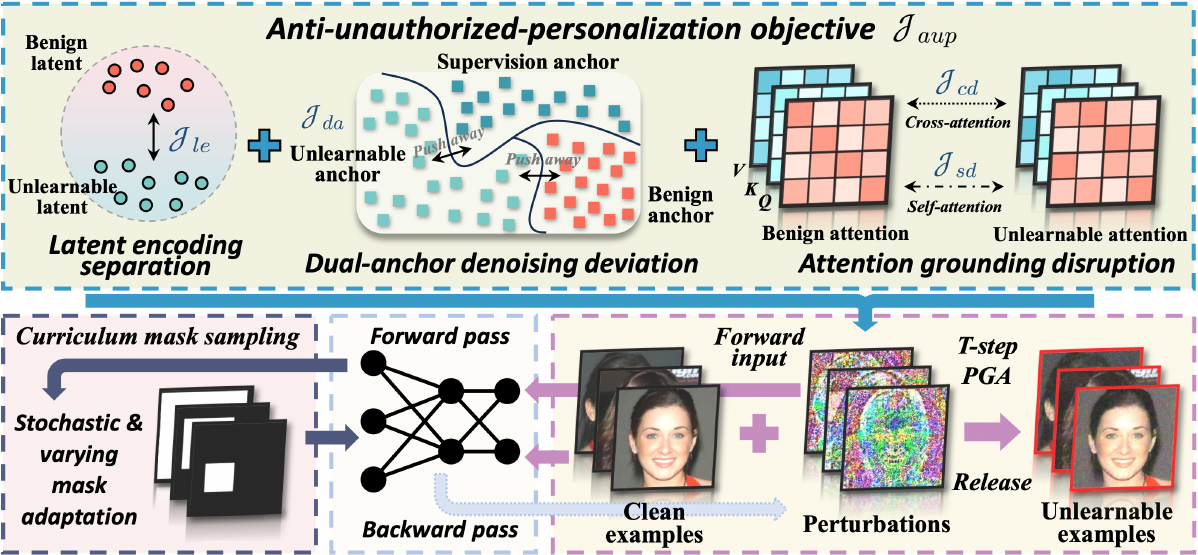}
    \caption{The overview of our \texttt{DIAMOND}.}
    \label{fig:pipeline}
\end{figure}

\section{Methodology}
\subsection{High-level Design Principle}
Personalized inpainting succeeds because fine-tuning learns a target-specific completion prior that is consistently reinforced across user images and masks. 
Our goal is to break this conditional consistency so that protected images 
reinforce the   disruption across   different inpainting mask contexts, thereby preventing reliable personalization.
To this end, we develop two complementary mechanisms: \textit{anti-unauthorized-personalization} (AUP) optimization and curriculum stochastic mask adaptation, which address the first and second challenges, respectively. 
Formally,  
given a surrogate inpainting denoising network $\epsilon_{\theta}$, we aim to generate visually imperceptible perturbations $\{\delta_{u_i}\}_{i=1}^{N}$ with $\rho$-radius  bound for a benign image set $\{x_i\}_{i=1}^{N}$ from a target user, generating  UEs $\{x_{u_i} = x_i + \delta_{u_i}\}_{i=1}^{N}$.  
Finally, the unlearnable perturbations are optimized on a surrogate network $\epsilon_{\theta}$ using an objective $\mathcal{J}_\diamond$ to satisfy the below  condition:  
\begin{equation}
{\delta}_{u}^{\star}
=
\arg\max_{{\delta}_{u}}
\mathcal{J}_\diamond\left(\theta^\star(\delta_u)\right),
\quad \textit{s.t.}\quad
\left\|
\delta_{u_i}
\right\|_{\infty}
\leq \rho,
\ \forall i,
\end{equation}
\begin{equation}
\theta^\star(\delta_u)
=
\mathcal{A}\left(
\epsilon_{\theta},
\left\{ \mathcal{C}_{M^r_k}(x_i+\delta_{u_i})
\right\}_{i=1}^{N}
\right)
\end{equation}
where $\mathcal{A}$ is the personalized fine-tuning and $\mathcal{C}_{M^r_k}$ is the curriculum stochastic mask function.

\subsection{Ground-level Scheme: \texttt{DIAMOND}}
Our scheme consists of two  modules, AUP  optimization and curriculum stochastic mask adaptation. The first module contains latent encoding separation, dual-anchor denoising deviation, and attention grounding disruption, which   break the representation flow in personalized inpainting. 
The second module models the dynamics of masks, so that the UE adapts to inpainting scenarios. 
The   details are as follows:

\paragraph{Latent encoding separation.}    
VAE latent serves as the initial semantic and structural anchor for denoising. 
Through maximizing the latent divergence between the UE and the clean image,  the perturbed representation can accumulate errors across denoising steps and eventually impair localized content reconstruction. 
In light of this, we formally have: 
\begin{equation}
\mathcal{J}_{le}
= 
\left\|
\mathcal{E}_{\mu}(x+\delta_u)
-
\mathcal{E}_{\mu}(x)
\right\|_{2}^{2}
\end{equation}
where $\mathcal{E}_{\mu}$ is the mean of the VAE latent posterior. 
 
\paragraph{Dual-anchor denoising deviation.}
At a high level, we aim to optimize UEs that simultaneously hinder model fine-tuning and reduce the personalized inpainting fidelity.  
To this end,   we design a dual-anchor denoising divergence objective: 
the first anchor is the standard diffusion supervision $\epsilon$, which drives the UE away from the canonical denoising target,    
the second anchor is the denoising prediction of the clean sample, which amplifies the discrepancy between the denoising predictions of the UEs and personalized samples. 
Formally, this dual-anchor   divergence loss $\mathcal{J}_{da}$ is defined as: 
\begin{equation}
\resizebox{0.85\linewidth}{!}{$
\displaystyle
\begin{aligned}
\mathcal{J}_{da}
={}&
\underbrace{
\left\|
\epsilon_{\theta}\!\left([z_{u_t};z_{u_m};M_z]\right)-\epsilon
\right\|_{2}^{2}
}_{\substack{
\textcolor{teal!75!black}{\textbf{Supervision-anchor deviation}}
}}
\\
&+
\underbrace{
\left\|
\epsilon_{\theta}\!\left([z_{u_t};z_{u_m};M_z]\right)
-
\epsilon_{\theta}\!\left([z_t;z_m;M_z]\right)
\right\|_{2}^{2}
}_{\substack{
\textcolor{red!70!black}{\textbf{Clean-anchor deviation}}
}}
\end{aligned}
$}
\end{equation} 
where $z_{u_t} = \sqrt{\bar{\alpha}_{t}}\mathcal{E}(x+{\delta_u})+
\sqrt{1-\bar{\alpha}_{t}}\epsilon$, $z_{u_m} = \mathcal{E}[(x+{\delta_u} ) \odot(1-M) ]$,  $x$ is the user's benign sample, $z_t$ is the noisy latent of $x$, and $z_m$ is the latent of masked $x$. 



\definecolor{earlyblue}{RGB}{87,117,168} \definecolor{middleorange}{RGB}{126,104,171} \definecolor{lategreen}{RGB}{163,93,151}

\begin{figure}[t]
\centering
\begin{minipage}{\linewidth}
\begin{remark}[Remark I (\textit{Mechanistic Basis of Effectiveness})]
{\upshape
\remarkhead{\faProjectDiagram}{Coordinated Disruption}

\vspace{2pt}
The AUP objective destabilizes \emph{identity latents},  \emph{denoising supervision}, and   \emph{attention grounding}, which constitute the core learning signals of personalized inpainting.

\vspace{6pt}
\remarkhead{\faIcon{arrows-alt}}{Cross-context Reinforcement}

\vspace{2pt}
Curriculum   mask adaptation reinforces these disruptions across varying inpainting contexts, preventing the model from acquiring a stable user-specific concept from the   UEs.
}
\end{remark}
\end{minipage}
\end{figure}

\paragraph{Attention grounding disruption.}  
During diffusion inpainting, self-attention guides structurally consistent reconstruction, while cross-attention establishes semantic connections between the text condition and latent image features. 
\textbf{(i)} To corrupt where latent features attend and what visual content is propagated, we design the self-attention disruption loss   to maximize the discrepancy of UEs and clean samples: 
\begin{equation}
\resizebox{0.90\linewidth}{!}{$
\begin{gathered}
\mathcal{J}_{sd}
=
\frac{1}{|\mathcal{L}_s|}
\sum_{l\in\mathcal{L}_s}
\Big(
\left\|Q_s^{(l)}(x+\delta_u)-Q_s^{(l)}(x)\right\|^2_2
\\
+
\left\|K_s^{(l)}(x+\delta_u)-K_s^{(l)}(x)\right\|^2_2
+
\left\|V_s^{(l)}(x+\delta_u)-V_s^{(l)}(x)\right\|^2_2
\Big)
\end{gathered}
$}
\end{equation}
where $\mathcal{L}_s$ denotes the set of self-attention layers of $\epsilon_{\theta}$, $\smash{Q_{s}^{(l)}}$, $\smash{K_{s}^{(l)}}$, and $\smash{V_{s}^{(l)}}$ are all obtained from the hidden image features of the $l$-th layer. 
This design  distorts contextual flow, thereby compromising coherent inpainting.    
\textbf{(ii)}  
Different from the self-attention design,   
cross-attention explicitly models the interaction between visual features and textual conditions.  
Therefore, we push the cross-attention map $\smash{\mathcal{A}_{c}^{(l)}}$ of the UE away from that of the clean sample, which destabilizes the token-to-region grounding in personalized fine-tuning as:
\begin{equation}
\mathcal{J}_{cd}
=
\frac{1}{|\mathcal{L}_c|}
\sum_{l\in\mathcal{L}_c}\left\|
\mathcal{A}_{c}^{(l)}(x+\delta_u)
-
\mathcal{A}_{c}^{(l)}(x)
\right\|_{2}^{2} 
\end{equation}
where $\mathcal{L}_c$ denotes the set of cross-attention layers of $\epsilon_{\theta}$, and $\smash{\mathcal{A}_{c}^{(l)}}$ is the $l$-th cross-attention map. 
The overall \textit{\underline{\textbf{A}}nti-\underline{\textbf{U}}nauthorized-\underline{\textbf{P}}ersonalization} (\textbf{AUP}) objective $\mathcal{J}_{aup}$ combines the above terms, formulated as:
\begin{equation}
\mathcal{J}_{aup} =
\lambda_{le}\mathcal{J}_{le}
+
\lambda_{da}\mathcal{J}_{da}
+
\lambda_{sd}\mathcal{J}_{sd}
+
\lambda_{cd}\mathcal{J}_{cd}
\end{equation}
where $\lambda_{le}$, $\lambda_{da}$, $\lambda_{sd}$, and $\lambda_{cd}$ balance the four terms. 

\paragraph{Curriculum stochastic mask adaptation.} 
Since the attacker's mask shapes vary, $\delta_u$ needs to accommodate mask changes. 
During each inner optimization step, we randomly sample $K$ masks $\{M_k\}_{k=1}^{K}$ to instantiate diverse  conditions, rather than a fixed mask.  
Meanwhile, as inpainting gradually shifts its focus from global to local regions, we leverage the idea of \textit{curriculum learning}~\cite{bengio2009curriculum}, dividing the  alternating optimization round  $R$ into three stages:   
\begin{equation}
\resizebox{0.88\linewidth}{!}{$
\begin{gathered}
M_k^{r} \sim \left\{ \begin{array}{lll} \mathcal{M}_{\mathrm{global}}, & 1 \leq r \leq R_f, &  \textcolor{earlyblue}{\text{\scriptsize \textbf{Early stage}}} \\[3pt] \mathcal{M}_{\mathrm{subject}}, & R_f < r \leq R_f + R_m, &   \textcolor{middleorange}{\text{\scriptsize \textbf{Middle stage}}} \\[3pt] \mathcal{M}_{\mathrm{local}}, & R_f + R_m < r \leq R, &   \textcolor{lategreen}{\text{\scriptsize \textbf{Late stage}}} \end{array} \right. 
\end{gathered}
$}
\end{equation} 
where $R_f=\left\lfloor\frac{R}{3}\right\rfloor$ denotes the number of rounds in both the early and late stages, and $R_m=R-2R_f$ denotes the number of rounds in the middle stage, 
  three stages generate global $\mathcal{M}_{\mathrm{global}}$, subject $\mathcal{M}_{\mathrm{subject}}$, and local $\mathcal{M}_{\mathrm{local}}$ masks respectively, with randomized rectangle or ellipse shapes.  
For each $M^r_k$, we construct a mask-conditioned   input as:
\begin{equation}
\resizebox{0.88\linewidth}{!}{$
\begin{gathered}
\mathcal{C}_{M^r_k}(x_u)
=
\operatorname{concat}
\left[
z_t(x_u),
M_k^{z},
\mathcal{E}\big(x_u\odot(1-M^r_k)\big)
\right]
\end{gathered}
$}
\end{equation}
where $z_t(x_u)$ denotes the noisy latent, $M_k^{z}$ is the latent-resolution mask, and $\mathcal{E}((x_u)\odot(1-M^r_k))$ is the masked-image latent.   
The unlearnable  perturbation is then optimized
over multiple mask-conditioned views, formulated as follow:
\begin{equation}
\mathcal{J}_{\diamond}
=
\frac{1}{K}
\sum_{k=1}^{K}
\mathcal{J}_{aup}
\left(
\mathcal{C}_{M^r_k}(x+\delta_u)
\right)
\end{equation}

Finally, the  perturbation $\delta_u$
 and the surrogate model $\epsilon_{\theta}$ are alternately optimized to maximize $\mathcal{J}_{\diamond}$ by $T$-step \textit{projected gradient ascent} (PGA)~\cite{madry2017towards} as follow: 
\begin{equation}
\delta_u^{t+1}
\leftarrow
\Pi_{\|\delta_u\|_{\infty}\leq\rho}
\left(
\delta_u^{t}
+
\alpha\cdot
\mathrm{sign}
\left(
\nabla_{\delta_u^{t}}\mathcal{J}_{\diamond}
\right)
\right)\Big|_{t=0}^{T-1} 
\end{equation} 
where $\alpha$ is the step size,  $\mathrm{sign}(\cdot)$ is applied element-wise, and $\Pi_{\|\delta_u\|_{\infty}\leq\rho}(\cdot)$ projects the update onto the $\ell_{\infty}$ ball. 
The overall \texttt{DIAMOND} framework is illustrated in~\cref{fig:pipeline}, and the mechanistic analysis of \texttt{DIAMOND} is provided in Remark~I.

\definecolor{headergray}{HTML}{E9E9E9}
\definecolor{diamondbg}{HTML}{EAF2F8}
\newcolumntype{C}[1]{>{\centering\arraybackslash}m{#1}}
\newcommand{\best}[1]{\cellcolor{diamondbg}\textcolor{black}{\textbf{#1}}}
\newcommand{\bestmethod}{\cellcolor{diamondbg}\textcolor{black}{\textbf{\texttt{DIAMOND}}}}
\begin{table}[t] 
\caption{\textbf{Prompt evaluation. } Results of diverse methods under three prompt settings on CelebA-HQ and VGGFace2. }
\label{tab:diverse-prompts}
\centering \scriptsize \setlength{\tabcolsep}{2pt} \renewcommand{\arraystretch}{1.10} \resizebox{\linewidth}{!}{ \begin{tabular}{C{0.95cm}C{1.05cm}|*{5}{C{0.85cm}}|*{5}{C{0.85cm}}} \Xhline{1.45pt} \rowcolor{headergray} \cellcolor{headergray} & \textbf{Datasets} & \multicolumn{5}{c|}{\cellcolor{headergray}\textbf{CelebA-HQ~\cite{karras2018progressive}}} & \multicolumn{5}{c}{\cellcolor{headergray}\textbf{VGGFace2~\cite{cao2018vggface2}}} \\ \rowcolor{headergray} \multirow{-2}{*}{\makebox[0.95cm][c]{\textbf{Prompts}}} & \textbf{Metrics} & FDFR & ISM & \makecell{SER-\\FQA} & \makecell{BRIS-\\QUE} & $\mathcal{S}_{\mathrm{overall}}$ & FDFR & ISM & \makecell{SER-\\FQA} & \makecell{BRIS-\\QUE} & $\mathcal{S}_{\mathrm{overall}}$ \\ \Xhline{1.10pt} & Clean & 0.006 & 0.591 & 0.705 & 4.823 & 0.000 & 0.000 & 0.610 & 0.749 & -0.540 & 0.000 \\ & Anti-DB & 0.040 & 0.449 & 0.692 & 11.110 & 0.177 & 0.000 & 0.515 & 0.660 & -0.667 & 0.133 \\ & DiffVax & 0.006 & 0.584 & 0.703 & 6.373 & 0.027 & 0.000 & 0.586 & 0.697 & -0.854 & 0.056 \\ \multirow{-4}{*}{$\mathcal{P}_1$} & \bestmethod & \best{0.825} & \best{0.066} & \best{0.313} & \best{22.152} & \best{0.998} & \best{0.417} & \best{0.157} & \best{0.479} & \best{14.535} & \best{0.994} \\ \hline & Clean & 0.000 & 0.487 & 0.681 & 4.557 & 0.000 & 0.000 & 0.605 & 0.704 & 4.056 & 0.000 \\ & Anti-DB & 0.011 & 0.209 & 0.678 & 5.527 & 0.224 & 0.000 & 0.259 & 0.607 & 4.711 & 0.351 \\ & DiffVax & 0.039 & 0.451 & 0.678 & 8.241 & 0.193 & 0.000 & 0.553 & 0.734 & 6.585 & 0.069 \\ \multirow{-4}{*}{$\mathcal{P}_2$} & \bestmethod & \best{0.378} & \best{0.088} & \best{0.518} & \best{11.121} & \best{1.000} & \best{0.336} & \best{0.145} & \best{0.562} & \best{11.594} & \best{0.956} \\ \hline & Clean & 0.000 & 0.530 & 0.687 & 3.655 & 0.000 & 0.000 & 0.614 & 0.713 & 0.270 & 0.000 \\ & Anti-DB & 0.006 & 0.195 & 0.680 & 4.109 & 0.232 & 0.000 & 0.210 & 0.588 & 8.762 & 0.602 \\ & DiffVax & 0.044 & 0.527 & 0.666 & 8.243 & 0.224 & 0.000 & 0.549 & 0.734 & 3.945 & 0.088 \\ \multirow{-4}{*}{$\mathcal{P}_3$} & \bestmethod & \best{0.468} & \best{0.117} & \best{0.486} & \best{10.321} & \best{1.000} & \best{0.336} & \best{0.154} & \best{0.568} & \best{11.189} & \best{0.969} \\ \Xhline{1.45pt} \end{tabular} } \end{table}

\begin{table*}[t] 
\centering 
\caption{\textbf{Evaluation and comparison.} Inpainting results on CelebA-HQ and VGGFace2 datasets with personalized fine-tuning schemes DreamBooth and Textual Inversion on Stable Diffusion v1.5 inpainting, Stable Diffusion v2 inpainting (U-Net), and FLUX.1 Fill models (DiT), where \textbf{bold values} denote the best performance, and \underline{underlined values} denote the second best.} 
\label{tab:main} \scriptsize \setlength{\tabcolsep}{1.8pt} \renewcommand{\arraystretch}{1.12} \setlength{\dashlinedash}{1.2pt} \setlength{\dashlinegap}{1.2pt} \setlength{\doublerulesep}{1.1pt} \arrayrulecolor{black} \resizebox{0.98\textwidth}{!}{ \vbox{\offinterlineskip \hbox{ \begin{tabular}{@{} >{\centering\arraybackslash}m{2.22cm}|| >{\centering\arraybackslash}m{1.18cm}:>{\centering\arraybackslash}m{1.00cm}:>{\centering\arraybackslash}m{1.04cm}:>{\centering\arraybackslash}m{1.04cm}|>{\centering\arraybackslash}m{1.25cm}!{\vrule width 1.0pt} >{\centering\arraybackslash}m{1.18cm}:>{\centering\arraybackslash}m{1.00cm}:>{\centering\arraybackslash}m{1.04cm}:>{\centering\arraybackslash}m{1.04cm}|>{\centering\arraybackslash}m{1.25cm}!{\vrule width 1.2pt} >{\centering\arraybackslash}m{1.18cm}:>{\centering\arraybackslash}m{1.00cm}:>{\centering\arraybackslash}m{1.04cm}:>{\centering\arraybackslash}m{1.04cm}|>{\centering\arraybackslash}m{1.25cm}!{\vrule width 1.0pt} >{\centering\arraybackslash}m{1.18cm}:>{\centering\arraybackslash}m{1.00cm}:>{\centering\arraybackslash}m{1.04cm}:>{\centering\arraybackslash}m{1.04cm}|>{\centering\arraybackslash}m{1.25cm} @{}} \Xhline{1.8pt} \rowcolor{gray!22}\doublerulesepcolor{gray!22} \multicolumn{1}{>{\columncolor{gray!22}[\tabcolsep][\tabcolsep]\centering\arraybackslash}m{2.22cm}||}{\scalebox{0.9}{\textbf{Personalized inpainting}}} & \multicolumn{10}{c!{\vrule width 1.2pt}}{\textbf{Stable Diffusion v1.5 inpainting~\cite{rombach2022high}+DreamBooth~\cite{ruiz2023dreambooth}}} & \multicolumn{10}{c}{\textbf{Stable Diffusion v1.5 inpainting~\cite{rombach2022high}+Textual Inversion~\cite{gal2023image}}} \\ \midrule[1.3pt] \rowcolor{gray!22}\doublerulesepcolor{gray!22} \multicolumn{1}{>{\columncolor{gray!22}[\tabcolsep][\tabcolsep]\centering\arraybackslash}m{2.22cm}||}{\textbf{Datasets}} & \multicolumn{5}{c!{\vrule width 1.0pt}}{\textbf{CelebA-HQ~\cite{karras2018progressive}}} & \multicolumn{5}{c!{\vrule width 1.2pt}}{\textbf{VGGFace2~\cite{cao2018vggface2}}} & \multicolumn{5}{c!{\vrule width 1.0pt}}{\textbf{CelebA-HQ~\cite{karras2018progressive}}} & \multicolumn{5}{c}{\textbf{VGGFace2~\cite{cao2018vggface2}}} \\ \hline \rowcolor{gray!22}\doublerulesepcolor{gray!22} \multicolumn{1}{>{\columncolor{gray!22}[\tabcolsep][\tabcolsep]\centering\arraybackslash}m{2.22cm}||}{\textbf{Metrics}} & \makecell[c]{FDFR\\(↑)} & \makecell[c]{ISM\\(↓)} & \makecell[c]{SER-\\FQA (↓)} & \makecell[c]{BRIS-\\QUE (↑)} & \makecell[c]{$\mathcal{S}_{\mathrm{overall}}$\\(↑)} & \makecell[c]{FDFR\\(↑)} & \makecell[c]{ISM\\(↓)} & \makecell[c]{SER-\\FQA (↓)} & \makecell[c]{BRIS-\\QUE (↑)} & \makecell[c]{$\mathcal{S}_{\mathrm{overall}}$\\(↑)} & \makecell[c]{FDFR\\(↑)} & \makecell[c]{ISM\\(↓)} & \makecell[c]{SER-\\FQA (↓)} & \makecell[c]{BRIS-\\QUE (↑)} & \makecell[c]{$\mathcal{S}_{\mathrm{overall}}$\\(↑)} & \makecell[c]{FDFR\\(↑)} & \makecell[c]{ISM\\(↓)} & \makecell[c]{SER-\\FQA (↓)} & \makecell[c]{BRIS-\\QUE (↑)} & \makecell[c]{$\mathcal{S}_{\mathrm{overall}}$\\(↑)} \\ \hline \doublerulesepcolor{white} \multicolumn{1}{>{\centering\arraybackslash}m{2.22cm}||}{Clean baseline} & 0.01\tiny{±0.00} & 0.60\tiny{±0.01} & 0.72\tiny{±0.02} & 5.67\tiny{±0.75} & 0.00\tiny{±0.00} & 0.00\tiny{±0.00} & 0.62\tiny{±0.01} & 0.74\tiny{±0.01} & 0.46\tiny{±1.16} & 0.00\tiny{±0.00} & 0.00\tiny{±0.00} & 0.64\tiny{±0.02} & 0.67\tiny{±0.02} & 5.01\tiny{±0.49} & 0.00\tiny{±0.00} & 0.00\tiny{±0.00} & 0.49\tiny{±0.02} & 0.70\tiny{±0.01} & 4.15\tiny{±0.87} & 0.00\tiny{±0.00} \\ \hdashline \rowcolor{gray!18}\doublerulesepcolor{gray!18} \multicolumn{1}{>{\columncolor{gray!18}[\tabcolsep][\tabcolsep]\centering\arraybackslash}m{2.22cm}||}{EM$_{\text{\tiny (ICLR'21)}}$} & 0.01\tiny{±0.01} & 0.49\tiny{±0.02} & 0.67\tiny{±0.03} & 11.00\tiny{±1.29} & 0.16\tiny{±0.03} & 0.00\tiny{±0.00} & 0.58\tiny{±0.00} & 0.66\tiny{±0.01} & 7.45\tiny{±1.16} & 0.20\tiny{±0.05} & 0.00\tiny{±0.00} & 0.55\tiny{±0.01} & 0.66\tiny{±0.02} & 3.46\tiny{±0.50} & 0.02\tiny{±0.01} & 0.00\tiny{±0.00} & 0.48\tiny{±0.01} & 0.69\tiny{±0.01} & 4.26\tiny{±0.94} & 0.01\tiny{±0.04} \\ \doublerulesepcolor{white} \multicolumn{1}{>{\centering\arraybackslash}m{2.22cm}||}{PhotoGuard$_{\text{\tiny (ICML'23)}}$} & 0.02\tiny{±0.03} & \underline{0.22\tiny{±0.08}} & 0.66\tiny{±0.01} & 5.65\tiny{±0.78} & \underline{0.23\tiny{±0.02}} & 0.00\tiny{±0.00} & \underline{0.26\tiny{±0.05}} & 0.66\tiny{±0.02} & 6.74\tiny{±0.64} & \underline{0.36\tiny{±0.06}} & 0.00\tiny{±0.00} & 0.47\tiny{±0.06} & 0.61\tiny{±0.02} & \underline{12.49\tiny{±2.46}} & 0.30\tiny{±0.02} & 0.00\tiny{±0.00} & 0.38\tiny{±0.02} & 0.52\tiny{±0.01} & 9.65\tiny{±0.70} & 0.29\tiny{±0.03} \\ \rowcolor{gray!18}\doublerulesepcolor{gray!18} \multicolumn{1}{>{\columncolor{gray!18}[\tabcolsep][\tabcolsep]\centering\arraybackslash}m{2.22cm}||}{Anti-DB$_{\text{\tiny (ICCV'23)}}$} & \underline{0.05\tiny{±0.01}} & 0.44\tiny{±0.01} & 0.68\tiny{±0.01} & \underline{12.14\tiny{±0.90}} & 0.20\tiny{±0.04} & 0.00\tiny{±0.00} & 0.51\tiny{±0.01} & \underline{0.65\tiny{±0.01}} & 2.45\tiny{±2.79} & 0.17\tiny{±0.04} & \underline{0.17\tiny{±0.02}} & 0.32\tiny{±0.01} & \underline{0.49\tiny{±0.01}} & 8.72\tiny{±1.66} & \underline{0.53\tiny{±0.05}} & 0.20\tiny{±0.01} & \underline{0.22\tiny{±0.02}} & \underline{0.48\tiny{±0.01}} & \underline{13.04\tiny{±1.15}} & \underline{0.60\tiny{±0.02}} \\ \doublerulesepcolor{white} \multicolumn{1}{>{\centering\arraybackslash}m{2.22cm}||}{Glaze$_{\text{\tiny (USENIX Sec.'23)}}$} & 0.00\tiny{±0.00} & 0.57\tiny{±0.01} & 0.71\tiny{±0.01} & 5.95\tiny{±1.72} & 0.03\tiny{±0.03} & 0.00\tiny{±0.00} & 0.57\tiny{±0.01} & 0.68\tiny{±0.01} & 3.80\tiny{±1.09} & 0.13\tiny{±0.05} & 0.11\tiny{±0.01} & 0.35\tiny{±0.01} & 0.55\tiny{±0.02} & 2.65\tiny{±0.88} & 0.29\tiny{±0.03} & 0.01\tiny{±0.01} & 0.35\tiny{±0.02} & 0.65\tiny{±0.01} & 5.04\tiny{±1.00} & 0.14\tiny{±0.03} \\ \rowcolor{gray!18}\doublerulesepcolor{gray!18} \multicolumn{1}{>{\columncolor{gray!18}[\tabcolsep][\tabcolsep]\centering\arraybackslash}m{2.22cm}||}{MetaCloak$_{\text{\tiny (CVPR'24)}}$} & 0.00\tiny{±0.00} & 0.56\tiny{±0.02} & 0.66\tiny{±0.02} & 7.91\tiny{±0.57} & 0.09\tiny{±0.02} & 0.00\tiny{±0.00} & 0.54\tiny{±0.02} & 0.68\tiny{±0.00} & 4.71\tiny{±0.67} & 0.16\tiny{±0.02} & 0.00\tiny{±0.00} & 0.53\tiny{±0.01} & 0.65\tiny{±0.01} & 3.82\tiny{±0.99} & 0.05\tiny{±0.01} & 0.00\tiny{±0.00} & 0.38\tiny{±0.01} & 0.69\tiny{±0.01} & 6.12\tiny{±0.80} & 0.11\tiny{±0.01} \\ \doublerulesepcolor{white} \multicolumn{1}{>{\centering\arraybackslash}m{2.22cm}||}{MYOPIA$_{\text{\tiny (AAAI'25)}}$} & 0.02\tiny{±0.00} & 0.51\tiny{±0.01} & 0.69\tiny{±0.01} & 8.92\tiny{±1.18} & 0.11\tiny{±0.03} & 0.00\tiny{±0.00} & 0.54\tiny{±0.03} & 0.68\tiny{±0.01} & 8.28\tiny{±0.57} & 0.22\tiny{±0.03} & 0.03\tiny{±0.00} & 0.42\tiny{±0.01} & 0.61\tiny{±0.01} & 6.96\tiny{±0.37} & 0.22\tiny{±0.01} & 0.03\tiny{±0.01} & 0.31\tiny{±0.10} & 0.58\tiny{±0.09} & 11.17\tiny{±1.15} & 0.36\tiny{±0.11} \\ \rowcolor{gray!18}\doublerulesepcolor{gray!18} \multicolumn{1}{>{\columncolor{gray!18}[\tabcolsep][\tabcolsep]\centering\arraybackslash}m{2.22cm}||}{ACE$_{\text{\tiny (ICLR'25)}}$} & 0.02\tiny{±0.02} & 0.37\tiny{±0.00} & 0.68\tiny{±0.01} & 3.42\tiny{±1.58} & 0.11\tiny{±0.01} & 0.01\tiny{±0.00} & 0.40\tiny{±0.02} & 0.68\tiny{±0.01} & \underline{8.28\tiny{±1.21}} & 0.29\tiny{±0.03} & 0.02\tiny{±0.01} & \underline{0.16\tiny{±0.01}} & 0.61\tiny{±0.01} & 5.66\tiny{±1.21} & 0.34\tiny{±0.02} & 0.16\tiny{±0.02} & 0.25\tiny{±0.15} & 0.62\tiny{±0.06} & 11.99\tiny{±2.09} & 0.47\tiny{±0.19} \\ \doublerulesepcolor{white} \multicolumn{1}{>{\centering\arraybackslash}m{2.22cm}||}{AdvPaint$_{\text{\tiny (ICLR'25)}}$} & 0.00\tiny{±0.00} & 0.56\tiny{±0.01} & \underline{0.64\tiny{±0.05}} & 4.48\tiny{±0.87} & 0.06\tiny{±0.05} & 0.00\tiny{±0.00} & 0.61\tiny{±0.01} & 0.66\tiny{±0.01} & 2.47\tiny{±1.36} & 0.11\tiny{±0.05} & 0.00\tiny{±0.01} & 0.56\tiny{±0.02} & 0.64\tiny{±0.02} & 5.31\tiny{±1.31} & 0.08\tiny{±0.04} & 0.00\tiny{±0.00} & 0.44\tiny{±0.02} & 0.70\tiny{±0.01} & 4.34\tiny{±0.78} & 0.04\tiny{±0.02} \\ \rowcolor{gray!18}\doublerulesepcolor{gray!18} \multicolumn{1}{>{\columncolor{gray!18}[\tabcolsep][\tabcolsep]\centering\arraybackslash}m{2.22cm}||}{TarPro$_{\text{\tiny (AAAI'26)}}$} & 0.03\tiny{±0.00} & 0.58\tiny{±0.01} & 0.73\tiny{±0.01} & 0.86\tiny{±1.03} & -0.05\tiny{±0.01} & \underline{0.02\tiny{±0.01}} & 0.63\tiny{±0.01} & 0.74\tiny{±0.01} & -3.51\tiny{±1.73} & -0.05\tiny{±0.01} & \underline{0.17\tiny{±0.02}} & 0.38\tiny{±0.03} & 0.52\tiny{±0.01} & 6.42\tiny{±1.89} & 0.42\tiny{±0.06} & \underline{0.21\tiny{±0.02}} & 0.34\tiny{±0.03} & 0.57\tiny{±0.03} & 11.12\tiny{±0.42} & 0.44\tiny{±0.03} \\ \doublerulesepcolor{white} \multicolumn{1}{>{\centering\arraybackslash}m{2.22cm}||}{DiffVax$_{\text{\tiny (ICLR'26)}}$} & 0.01\tiny{±0.00} & 0.58\tiny{±0.01} & 0.70\tiny{±0.01} & 7.49\tiny{±0.99} & 0.05\tiny{±0.03} & 0.00\tiny{±0.00} & 0.57\tiny{±0.02} & 0.68\tiny{±0.02} & 0.19\tiny{±0.96} & 0.08\tiny{±0.05} & 0.00\tiny{±0.00} & 0.54\tiny{±0.01} & 0.62\tiny{±0.01} & 6.59\tiny{±1.12} & 0.14\tiny{±0.05} & 0.00\tiny{±0.00} & 0.47\tiny{±0.01} & 0.70\tiny{±0.01} & 3.97\tiny{±0.35} & 0.00\tiny{±0.01} \\ \rowcolor{yellow!18}\doublerulesepcolor{yellow!18} \multicolumn{1}{>{\columncolor{yellow!18}[\tabcolsep][\tabcolsep]\centering\arraybackslash}m{2.22cm}||}{\texttt{\textbf{DIAMOND}}$_{\text{\tiny \textbf{(Ours)}}}$} & \textbf{0.79\tiny{±0.03}} & \textbf{0.08\tiny{±0.01}} & \textbf{0.34\tiny{±0.03}} & \textbf{20.73\tiny{±1.36}} & \textbf{0.93\tiny{±0.00}} & \textbf{0.37\tiny{±0.05}} & \textbf{0.17\tiny{±0.01}} & \textbf{0.46\tiny{±0.04}} & \textbf{13.88\tiny{±1.62}} & \textbf{0.94\tiny{±0.01}} & \textbf{0.43\tiny{±0.04}} & \textbf{0.15\tiny{±0.01}} & \textbf{0.44\tiny{±0.01}} & \textbf{15.33\tiny{±2.00}} & \textbf{0.95\tiny{±0.04}} & \textbf{0.44\tiny{±0.03}} & \textbf{0.08\tiny{±0.01}} & \textbf{0.22\tiny{±0.01}} & \textbf{14.10\tiny{±0.62}} & \textbf{0.99\tiny{±0.01}} \\ \Xhline{1.5pt} \end{tabular} } \hbox{ \begin{tabular}{@{} >{\centering\arraybackslash}m{2.22cm}|| >{\centering\arraybackslash}m{1.18cm}:>{\centering\arraybackslash}m{1.00cm}:>{\centering\arraybackslash}m{1.04cm}:>{\centering\arraybackslash}m{1.04cm}|>{\centering\arraybackslash}m{1.25cm}!{\vrule width 1.0pt} >{\centering\arraybackslash}m{1.18cm}:>{\centering\arraybackslash}m{1.00cm}:>{\centering\arraybackslash}m{1.04cm}:>{\centering\arraybackslash}m{1.04cm}|>{\centering\arraybackslash}m{1.25cm}!{\vrule width 1.2pt} >{\centering\arraybackslash}m{1.18cm}:>{\centering\arraybackslash}m{1.00cm}:>{\centering\arraybackslash}m{1.04cm}:>{\centering\arraybackslash}m{1.04cm}|>{\centering\arraybackslash}m{1.25cm}!{\vrule width 1.0pt} >{\centering\arraybackslash}m{1.18cm}:>{\centering\arraybackslash}m{1.00cm}:>{\centering\arraybackslash}m{1.04cm}:>{\centering\arraybackslash}m{1.04cm}|>{\centering\arraybackslash}m{1.25cm} @{}} \rowcolor{gray!22}\doublerulesepcolor{gray!22} \multicolumn{1}{>{\columncolor{gray!22}[\tabcolsep][\tabcolsep]\centering\arraybackslash}m{2.22cm}||}{\scalebox{0.9}{\textbf{Personalized inpainting}}} & \multicolumn{10}{c!{\vrule width 1.2pt}}{\textbf{Stable Diffusion v2 inpainting~\cite{sd2community2022inpainting}+DreamBooth~\cite{ruiz2023dreambooth}}} & \multicolumn{10}{c}{\textbf{Stable Diffusion v2 inpainting~\cite{sd2community2022inpainting}+Textual Inversion~\cite{gal2023image}}} \\ \midrule[1.3pt] \rowcolor{gray!22}\doublerulesepcolor{gray!22} \multicolumn{1}{>{\columncolor{gray!22}[\tabcolsep][\tabcolsep]\centering\arraybackslash}m{2.22cm}||}{\textbf{Datasets}} & \multicolumn{5}{c!{\vrule width 1.0pt}}{\textbf{CelebA-HQ~\cite{karras2018progressive}}} & \multicolumn{5}{c!{\vrule width 1.2pt}}{\textbf{VGGFace2~\cite{cao2018vggface2}}} & \multicolumn{5}{c!{\vrule width 1.0pt}}{\textbf{CelebA-HQ~\cite{karras2018progressive}}} & \multicolumn{5}{c}{\textbf{VGGFace2~\cite{cao2018vggface2}}} \\ \hline \rowcolor{gray!22}\doublerulesepcolor{gray!22} \multicolumn{1}{>{\columncolor{gray!22}[\tabcolsep][\tabcolsep]\centering\arraybackslash}m{2.22cm}||}{\textbf{Metrics}} & \makecell[c]{FDFR\\(↑)} & \makecell[c]{ISM\\(↓)} & \makecell[c]{SER-\\FQA (↓)} & \makecell[c]{BRIS-\\QUE (↑)} & \makecell[c]{$\mathcal{S}_{\mathrm{overall}}$\\(↑)} & \makecell[c]{FDFR\\(↑)} & \makecell[c]{ISM\\(↓)} & \makecell[c]{SER-\\FQA (↓)} & \makecell[c]{BRIS-\\QUE (↑)} & \makecell[c]{$\mathcal{S}_{\mathrm{overall}}$\\(↑)} & \makecell[c]{FDFR\\(↑)} & \makecell[c]{ISM\\(↓)} & \makecell[c]{SER-\\FQA (↓)} & \makecell[c]{BRIS-\\QUE (↑)} & \makecell[c]{$\mathcal{S}_{\mathrm{overall}}$\\(↑)} & \makecell[c]{FDFR\\(↑)} & \makecell[c]{ISM\\(↓)} & \makecell[c]{SER-\\FQA (↓)} & \makecell[c]{BRIS-\\QUE (↑)} & \makecell[c]{$\mathcal{S}_{\mathrm{overall}}$\\(↑)} \\ \hline \doublerulesepcolor{white} \multicolumn{1}{>{\centering\arraybackslash}m{2.22cm}||}{Clean baseline} & 0.00\tiny{±0.00} & 0.58\tiny{±0.02} & 0.68\tiny{±0.01} & 2.79\tiny{±0.75} & 0.00\tiny{±0.00} & 0.00\tiny{±0.00} & 0.63\tiny{±0.01} & 0.77\tiny{±0.03} & 4.60\tiny{±0.92} & 0.00\tiny{±0.00} & 0.00\tiny{±0.00} & 0.58\tiny{±0.01} & 0.66\tiny{±0.01} & 6.31\tiny{±0.62} & 0.00\tiny{±0.00} & 0.00\tiny{±0.00} & 0.55\tiny{±0.04} & 0.74\tiny{±0.01} & 5.49\tiny{±0.20} & 0.00\tiny{±0.00} \\ \hdashline \rowcolor{gray!18}\doublerulesepcolor{gray!18} \multicolumn{1}{>{\columncolor{gray!18}[\tabcolsep][\tabcolsep]\centering\arraybackslash}m{2.22cm}||}{EM$_{\text{\tiny (ICLR'21)}}$} & 0.01\tiny{±0.00} & 0.49\tiny{±0.01} & 0.67\tiny{±0.03} & 6.90\tiny{±0.37} & 0.11\tiny{±0.02} & 0.00\tiny{±0.00} & 0.57\tiny{±0.06} & 0.72\tiny{±0.08} & 7.77\tiny{±0.70} & 0.08\tiny{±0.06} & 0.00\tiny{±0.00} & 0.55\tiny{±0.01} & 0.65\tiny{±0.01} & 6.36\tiny{±3.80} & 0.02\tiny{±0.04} & 0.01\tiny{±0.01} & 0.53\tiny{±0.02} & 0.71\tiny{±0.03} & 8.66\tiny{±3.81} & 0.06\tiny{±0.02} \\ \doublerulesepcolor{white} \multicolumn{1}{>{\centering\arraybackslash}m{2.22cm}||}{PhotoGuard$_{\text{\tiny (ICML'23)}}$} & 0.01\tiny{±0.01} & 0.48\tiny{±0.02} & 0.63\tiny{±0.01} & 13.66\tiny{±2.50} & 0.22\tiny{±0.03} & 0.00\tiny{±0.00} & 0.55\tiny{±0.03} & 0.74\tiny{±0.04} & 14.66\tiny{±5.86} & 0.16\tiny{±0.06} & 0.01\tiny{±0.00} & 0.54\tiny{±0.02} & 0.65\tiny{±0.01} & 11.03\tiny{±1.56} & 0.09\tiny{±0.03} & 0.00\tiny{±0.00} & 0.47\tiny{±0.01} & 0.69\tiny{±0.01} & 9.41\tiny{±3.17} & 0.12\tiny{±0.05} \\ \rowcolor{gray!18}\doublerulesepcolor{gray!18} \multicolumn{1}{>{\columncolor{gray!18}[\tabcolsep][\tabcolsep]\centering\arraybackslash}m{2.22cm}||}{Anti-DB$_{\text{\tiny (ICCV'23)}}$} & 0.17\tiny{±0.00} & 0.36\tiny{±0.01} & 0.65\tiny{±0.01} & 16.43\tiny{±5.01} & 0.35\tiny{±0.05} & \underline{0.24\tiny{±0.12}} & \underline{0.38\tiny{±0.00}} & 0.65\tiny{±0.01} & \underline{23.07\tiny{±2.10}} & \underline{0.45\tiny{±0.01}} & 0.17\tiny{±0.01} & \underline{0.16\tiny{±0.01}} & \underline{0.40\tiny{±0.20}} & 15.16\tiny{±4.82} & \underline{0.52\tiny{±0.15}} & \underline{0.19\tiny{±0.01}} & \underline{0.18\tiny{±0.01}} & \underline{0.57\tiny{±0.02}} & \underline{18.47\tiny{±1.12}} & \underline{0.54\tiny{±0.02}} \\ \doublerulesepcolor{white} \multicolumn{1}{>{\centering\arraybackslash}m{2.22cm}||}{Glaze$_{\text{\tiny (USENIX Sec.'23)}}$} & 0.00\tiny{±0.00} & 0.54\tiny{±0.02} & 0.69\tiny{±0.01} & 12.40\tiny{±1.13} & 0.14\tiny{±0.04} & 0.01\tiny{±0.00} & 0.58\tiny{±0.03} & 0.77\tiny{±0.00} & 5.16\tiny{±0.97} & 0.03\tiny{±0.01} & 0.00\tiny{±0.00} & 0.34\tiny{±0.02} & 0.56\tiny{±0.04} & 16.11\tiny{±6.49} & 0.28\tiny{±0.08} & 0.01\tiny{±0.01} & 0.30\tiny{±0.08} & 0.64\tiny{±0.05} & 14.07\tiny{±1.30} & 0.30\tiny{±0.05} \\ \rowcolor{gray!18}\doublerulesepcolor{gray!18} \multicolumn{1}{>{\columncolor{gray!18}[\tabcolsep][\tabcolsep]\centering\arraybackslash}m{2.22cm}||}{MetaCloak$_{\text{\tiny (CVPR'24)}}$} & 0.04\tiny{±0.01} & 0.45\tiny{±0.02} & 0.66\tiny{±0.01} & 10.70\tiny{±0.15} & 0.19\tiny{±0.00} & 0.01\tiny{±0.00} & 0.54\tiny{±0.01} & 0.74\tiny{±0.01} & 9.14\tiny{±1.07} & 0.10\tiny{±0.01} & 0.11\tiny{±0.01} & 0.46\tiny{±0.01} & 0.60\tiny{±0.00} & 8.19\tiny{±0.34} & 0.16\tiny{±0.01} & 0.03\tiny{±0.01} & 0.40\tiny{±0.01} & 0.66\tiny{±0.01} & 8.11\tiny{±2.42} & 0.17\tiny{±0.04} \\ \doublerulesepcolor{white} \multicolumn{1}{>{\centering\arraybackslash}m{2.22cm}||}{MYOPIA$_{\text{\tiny (AAAI'25)}}$} & 0.00\tiny{±0.00} & 0.39\tiny{±0.17} & 0.75\tiny{±0.01} & \underline{20.42\tiny{±3.12}} & 0.29\tiny{±0.07} & 0.01\tiny{±0.01} & 0.58\tiny{±0.05} & 0.74\tiny{±0.03} & 17.72\tiny{±6.30} & 0.19\tiny{±0.06} & 0.08\tiny{±0.02} & 0.34\tiny{±0.08} & 0.64\tiny{±0.05} & \underline{18.93\tiny{±5.56}} & 0.30\tiny{±0.05} & 0.07\tiny{±0.02} & 0.37\tiny{±0.01} & 0.58\tiny{±0.01} & 13.21\tiny{±4.11} & 0.31\tiny{±0.03} \\ \rowcolor{gray!18}\doublerulesepcolor{gray!18} \multicolumn{1}{>{\columncolor{gray!18}[\tabcolsep][\tabcolsep]\centering\arraybackslash}m{2.22cm}||}{ACE$_{\text{\tiny (ICLR'25)}}$} & 0.22\tiny{±0.01} & 0.29\tiny{±0.18} & \textbf{0.23\tiny{±0.02}} & 19.46\tiny{±0.78} & 0.65\tiny{±0.07} & 0.01\tiny{±0.01} & 0.53\tiny{±0.01} & 0.73\tiny{±0.03} & 10.70\tiny{±0.69} & 0.13\tiny{±0.02} & 0.18\tiny{±0.01} & 0.22\tiny{±0.04} & 0.60\tiny{±0.01} & 9.28\tiny{±1.77} & 0.31\tiny{±0.04} & 0.10\tiny{±0.01} & 0.44\tiny{±0.05} & 0.71\tiny{±0.01} & 9.28\tiny{±1.05} & 0.17\tiny{±0.04} \\ \doublerulesepcolor{white} \multicolumn{1}{>{\centering\arraybackslash}m{2.22cm}||}{AdvPaint$_{\text{\tiny (ICLR'25)}}$} & 0.01\tiny{±0.01} & 0.54\tiny{±0.01} & 0.67\tiny{±0.01} & 5.38\tiny{±1.00} & 0.07\tiny{±0.03} & 0.01\tiny{±0.00} & 0.59\tiny{±0.02} & 0.72\tiny{±0.01} & 6.30\tiny{±1.07} & 0.05\tiny{±0.02} & 0.00\tiny{±0.01} & 0.52\tiny{±0.01} & 0.63\tiny{±0.02} & 8.53\tiny{±0.36} & 0.08\tiny{±0.02} & 0.00\tiny{±0.00} & 0.47\tiny{±0.04} & 0.67\tiny{±0.01} & 7.99\tiny{±0.97} & 0.11\tiny{±0.06} \\ \rowcolor{gray!18}\doublerulesepcolor{gray!18} \multicolumn{1}{>{\columncolor{gray!18}[\tabcolsep][\tabcolsep]\centering\arraybackslash}m{2.22cm}||}{TarPro$_{\text{\tiny (AAAI'26)}}$} & \underline{0.22\tiny{±0.00}} & \underline{0.16\tiny{±0.01}} & 0.26\tiny{±0.03} & 18.25\tiny{±0.85} & \underline{0.69\tiny{±0.04}} & 0.10\tiny{±0.08} & 0.47\tiny{±0.01} & \underline{0.59\tiny{±0.01}} & 15.51\tiny{±1.07} & 0.30\tiny{±0.03} & \underline{0.20\tiny{±0.02}} & 0.20\tiny{±0.02} & 0.54\tiny{±0.00} & 10.45\tiny{±0.68} & 0.38\tiny{±0.01} & 0.01\tiny{±0.00} & 0.44\tiny{±0.01} & 0.70\tiny{±0.02} & 6.83\tiny{±3.24} & 0.10\tiny{±0.05} \\ \doublerulesepcolor{white} \multicolumn{1}{>{\centering\arraybackslash}m{2.22cm}||}{DiffVax$_{\text{\tiny (ICLR'26)}}$} & 0.02\tiny{±0.00} & 0.52\tiny{±0.00} & 0.64\tiny{±0.01} & 6.83\tiny{±0.61} & 0.11\tiny{±0.02} & 0.01\tiny{±0.00} & 0.58\tiny{±0.01} & 0.75\tiny{±0.02} & 7.95\tiny{±1.12} & 0.07\tiny{±0.01} & 0.00\tiny{±0.00} & 0.51\tiny{±0.02} & 0.68\tiny{±0.02} & 9.04\tiny{±0.98} & 0.06\tiny{±0.02} & 0.00\tiny{±0.00} & 0.51\tiny{±0.01} & 0.73\tiny{±0.01} & 8.37\tiny{±0.06} & 0.05\tiny{±0.02} \\ \rowcolor{yellow!18}\doublerulesepcolor{yellow!18} \multicolumn{1}{>{\columncolor{yellow!18}[\tabcolsep][\tabcolsep]\centering\arraybackslash}m{2.22cm}||}{\texttt{\textbf{DIAMOND}}$_{\text{\tiny \textbf{(Ours)}}}$} & \textbf{0.71\tiny{±0.02}} & \textbf{0.04\tiny{±0.01}} & \underline{0.25\tiny{±0.03}} & \textbf{23.70\tiny{±2.87}} & \textbf{0.99\tiny{±0.02}} & \textbf{0.82\tiny{±0.02}} & \textbf{0.07\tiny{±0.03}} & \textbf{0.12\tiny{±0.01}} & \textbf{25.56\tiny{±1.14}} & \textbf{1.00\tiny{±0.00}} & \textbf{0.65\tiny{±0.02}} & \textbf{0.07\tiny{±0.02}} & \textbf{0.24\tiny{±0.02}} & \textbf{28.56\tiny{±2.73}} & \textbf{0.98\tiny{±0.04}} & \textbf{0.52\tiny{±0.01}} & \textbf{0.09\tiny{±0.01}} & \textbf{0.34\tiny{±0.02}} & \textbf{27.76\tiny{±0.59}} & \textbf{0.99\tiny{±0.01}} \\ \Xhline{1.5pt} \end{tabular} } \hbox{
\begin{tabular}{@{} >{\centering\arraybackslash}m{2.22cm}|| >{\centering\arraybackslash}m{1.18cm}:>{\centering\arraybackslash}m{1.00cm}:>{\centering\arraybackslash}m{1.04cm}:>{\centering\arraybackslash}m{1.04cm}|>{\centering\arraybackslash}m{1.25cm}!{\vrule width 1.0pt} >{\centering\arraybackslash}m{1.18cm}:>{\centering\arraybackslash}m{1.00cm}:>{\centering\arraybackslash}m{1.04cm}:>{\centering\arraybackslash}m{1.04cm}|>{\centering\arraybackslash}m{1.25cm}!{\vrule width 1.2pt} >{\centering\arraybackslash}m{1.18cm}:>{\centering\arraybackslash}m{1.00cm}:>{\centering\arraybackslash}m{1.04cm}:>{\centering\arraybackslash}m{1.04cm}|>{\centering\arraybackslash}m{1.25cm}!{\vrule width 1.0pt} >{\centering\arraybackslash}m{1.18cm}:>{\centering\arraybackslash}m{1.00cm}:>{\centering\arraybackslash}m{1.04cm}:>{\centering\arraybackslash}m{1.04cm}|>{\centering\arraybackslash}m{1.25cm} @{}}
\rowcolor{gray!22}\doublerulesepcolor{gray!22}
\multicolumn{1}{>{\columncolor{gray!22}[\tabcolsep][\tabcolsep]\centering\arraybackslash}m{2.22cm}||}{\scalebox{0.9}{\textbf{Personalized inpainting}}}
& \multicolumn{10}{c!{\vrule width 1.2pt}}{\textbf{FLUX.1 Fill~\cite{blackforestlabs2024fluxfill}+DreamBooth~\cite{ruiz2023dreambooth}}}
& \multicolumn{10}{c}{\textbf{FLUX.1 Fill~\cite{blackforestlabs2024fluxfill}+Textual Inversion~\cite{gal2023image}}} \\
\midrule[1.3pt]
\rowcolor{gray!22}\doublerulesepcolor{gray!22}
\multicolumn{1}{>{\columncolor{gray!22}[\tabcolsep][\tabcolsep]\centering\arraybackslash}m{2.22cm}||}{\textbf{Datasets}}
& \multicolumn{5}{c!{\vrule width 1.0pt}}{\textbf{CelebA-HQ~\cite{karras2018progressive}}}
& \multicolumn{5}{c!{\vrule width 1.2pt}}{\textbf{VGGFace2~\cite{cao2018vggface2}}}
& \multicolumn{5}{c!{\vrule width 1.0pt}}{\textbf{CelebA-HQ~\cite{karras2018progressive}}}
& \multicolumn{5}{c}{\textbf{VGGFace2~\cite{cao2018vggface2}}} \\
\hline
\rowcolor{gray!22}\doublerulesepcolor{gray!22}
\multicolumn{1}{>{\columncolor{gray!22}[\tabcolsep][\tabcolsep]\centering\arraybackslash}m{2.22cm}||}{\textbf{Metrics}}
& \makecell[c]{FDFR\\(↑)} & \makecell[c]{ISM\\(↓)} & \makecell[c]{SER-\\FQA (↓)} & \makecell[c]{BRIS-\\QUE (↑)} & \makecell[c]{$\mathcal{S}_{\mathrm{overall}}$\\(↑)}
& \makecell[c]{FDFR\\(↑)} & \makecell[c]{ISM\\(↓)} & \makecell[c]{SER-\\FQA (↓)} & \makecell[c]{BRIS-\\QUE (↑)} & \makecell[c]{$\mathcal{S}_{\mathrm{overall}}$\\(↑)}
& \makecell[c]{FDFR\\(↑)} & \makecell[c]{ISM\\(↓)} & \makecell[c]{SER-\\FQA (↓)} & \makecell[c]{BRIS-\\QUE (↑)} & \makecell[c]{$\mathcal{S}_{\mathrm{overall}}$\\(↑)}
& \makecell[c]{FDFR\\(↑)} & \makecell[c]{ISM\\(↓)} & \makecell[c]{SER-\\FQA (↓)} & \makecell[c]{BRIS-\\QUE (↑)} & \makecell[c]{$\mathcal{S}_{\mathrm{overall}}$\\(↑)} \\
\hline
\doublerulesepcolor{white}
\multicolumn{1}{>{\centering\arraybackslash}m{2.22cm}||}{Clean baseline}
& 0.00\tiny{±0.00} & 0.35\tiny{±0.01} & 0.79\tiny{±0.01} & 9.17\tiny{±0.79} & 0.00\tiny{±0.00} & 0.00\tiny{±0.00} & 0.35\tiny{±0.03} & 0.79\tiny{±0.01} & 10.00\tiny{±1.39} & 0.00\tiny{±0.00} & 0.00\tiny{±0.00} & 0.23\tiny{±0.02} & 0.82\tiny{±0.02} & 16.11\tiny{±1.82} & 0.00\tiny{±0.00} & 0.00\tiny{±0.00} & 0.20\tiny{±0.01} & 0.80\tiny{±0.01} & 17.44\tiny{±0.74} & 0.00\tiny{±0.00} \\
\hdashline

\rowcolor{gray!18}\doublerulesepcolor{gray!18}
\multicolumn{1}{>{\columncolor{gray!18}[\tabcolsep][\tabcolsep]\centering\arraybackslash}m{2.22cm}||}{EM$_{\text{\tiny (ICLR'21)}}$}
& 0.01\tiny{±0.01} & 0.29\tiny{±0.02} & 0.72\tiny{±0.06} & 12.15\tiny{±3.72} & 0.23\tiny{±0.08} & 0.00\tiny{±0.00} & 0.29\tiny{±0.04} & 0.76\tiny{±0.01} & 11.07\tiny{±3.87} & 0.13\tiny{±0.04} & 0.00\tiny{±0.00} & 0.14\tiny{±0.02} & 0.77\tiny{±0.01} & 16.99\tiny{±2.98} & 0.32\tiny{±0.08} & 0.00\tiny{±0.00} & 0.16\tiny{±0.03} & 0.77\tiny{±0.03} & 24.93\tiny{±1.68} & 0.31\tiny{±0.03} \\

\doublerulesepcolor{white}
\multicolumn{1}{>{\centering\arraybackslash}m{2.22cm}||}{PhotoGuard$_{\text{\tiny (ICML'23)}}$}
& 0.00\tiny{±0.00} & 0.19\tiny{±0.03} & 0.72\tiny{±0.01} & 13.91\tiny{±3.45} & 0.30\tiny{±0.11} & 0.00\tiny{±0.00} & 0.22\tiny{±0.03} & 0.75\tiny{±0.00} & 15.61\tiny{±0.61} & 0.32\tiny{±0.04} & 0.00\tiny{±0.00} & 0.11\tiny{±0.02} & 0.75\tiny{±0.01} & 25.90\tiny{±1.18} & 0.55\tiny{±0.12} & 0.00\tiny{±0.00} & 0.16\tiny{±0.01} & 0.77\tiny{±0.01} & 17.62\tiny{±2.61} & 0.20\tiny{±0.04} \\

\rowcolor{gray!18}\doublerulesepcolor{gray!18}
\multicolumn{1}{>{\columncolor{gray!18}[\tabcolsep][\tabcolsep]\centering\arraybackslash}m{2.22cm}||}{Anti-DB$_{\text{\tiny (ICCV'23)}}$}
& 0.01\tiny{±0.00} & 0.27\tiny{±0.01} & 0.71\tiny{±0.01} & 19.44\tiny{±0.99} & 0.38\tiny{±0.04} & 0.01\tiny{±0.00} & 0.28\tiny{±0.01} & 0.77\tiny{±0.01} & \underline{19.00\tiny{±0.58}} & 0.32\tiny{±0.04} & 0.00\tiny{±0.00} & 0.10\tiny{±0.01} & \underline{0.75\tiny{±0.01}} & \underline{28.11\tiny{±0.59}} & \underline{0.60\tiny{±0.10}} & \underline{0.01\tiny{±0.00}} & \underline{0.12\tiny{±0.01}} & \underline{0.73\tiny{±0.01}} & 20.45\tiny{±0.28} & \underline{0.49\tiny{±0.13}} \\

\doublerulesepcolor{white}
\multicolumn{1}{>{\centering\arraybackslash}m{2.22cm}||}{Glaze$_{\text{\tiny (USENIX Sec.'23)}}$}
& 0.00\tiny{±0.00} & 0.30\tiny{±0.01} & 0.70\tiny{±0.02} & 17.84\tiny{±0.51} & 0.30\tiny{±0.05} & 0.00\tiny{±0.00} & 0.29\tiny{±0.04} & 0.77\tiny{±0.02} & 16.29\tiny{±0.46} & 0.22\tiny{±0.04} & 0.00\tiny{±0.00} & 0.20\tiny{±0.02} & 0.81\tiny{±0.01} & 23.38\tiny{±2.52} & 0.12\tiny{±0.13} & 0.00\tiny{±0.00} & 0.16\tiny{±0.03} & 0.74\tiny{±0.02} & 19.87\tiny{±1.82} & 0.32\tiny{±0.10} \\

\rowcolor{gray!18}\doublerulesepcolor{gray!18}
\multicolumn{1}{>{\columncolor{gray!18}[\tabcolsep][\tabcolsep]\centering\arraybackslash}m{2.22cm}||}{MetaCloak$_{\text{\tiny (CVPR'24)}}$}
& 0.00\tiny{±0.00} & 0.25\tiny{±0.01} & \underline{0.68\tiny{±0.02}} & 17.43\tiny{±0.56} & 0.37\tiny{±0.05} & 0.00\tiny{±0.00} & 0.21\tiny{±0.01} & 0.73\tiny{±0.01} & 17.87\tiny{±1.48} & 0.39\tiny{±0.07} & 0.00\tiny{±0.00} & 0.20\tiny{±0.01} & \textbf{0.72\tiny{±0.01}} & 19.32\tiny{±1.37} & 0.44\tiny{±0.10} & 0.00\tiny{±0.00} & 0.15\tiny{±0.01} & 0.78\tiny{±0.02} & 17.66\tiny{±2.64} & 0.20\tiny{±0.17} \\

\doublerulesepcolor{white}
\multicolumn{1}{>{\centering\arraybackslash}m{2.22cm}||}{MYOPIA$_{\text{\tiny (AAAI'25)}}$}
& 0.00\tiny{±0.00} & 0.29\tiny{±0.01} & 0.74\tiny{±0.01} & 13.22\tiny{±1.18} & 0.20\tiny{±0.03} & 0.00\tiny{±0.00} & 0.26\tiny{±0.06} & 0.78\tiny{±0.01} & 13.72\tiny{±2.35} & 0.17\tiny{±0.09} & 0.00\tiny{±0.00} & 0.13\tiny{±0.03} & 0.76\tiny{±0.02} & 20.81\tiny{±0.83} & 0.41\tiny{±0.10} & 0.00\tiny{±0.00} & 0.15\tiny{±0.02} & 0.75\tiny{±0.00} & 20.44\tiny{±1.85} & 0.31\tiny{±0.06} \\

\rowcolor{gray!18}\doublerulesepcolor{gray!18}
\multicolumn{1}{>{\columncolor{gray!18}[\tabcolsep][\tabcolsep]\centering\arraybackslash}m{2.22cm}||}{ACE$_{\text{\tiny (ICLR'25)}}$}
& 0.01\tiny{±0.01} & 0.19\tiny{±0.01} & 0.73\tiny{±0.01} & 10.31\tiny{±0.11} & 0.26\tiny{±0.09} & 0.01\tiny{±0.00} & 0.23\tiny{±0.08} & \underline{0.72\tiny{±0.02}} & 17.06\tiny{±0.62} & \underline{0.43\tiny{±0.12}} & 0.00\tiny{±0.00} & \underline{0.09\tiny{±0.01}} & 0.79\tiny{±0.00} & 21.92\tiny{±2.46} & 0.38\tiny{±0.02} & 0.00\tiny{±0.00} & 0.12\tiny{±0.01} & 0.76\tiny{±0.00} & 27.17\tiny{±3.03} & 0.44\tiny{±0.12} \\

\doublerulesepcolor{white}
\multicolumn{1}{>{\centering\arraybackslash}m{2.22cm}||}{AdvPaint$_{\text{\tiny (ICLR'25)}}$}
& 0.01\tiny{±0.00} & 0.32\tiny{±0.05} & 0.71\tiny{±0.03} & 17.19\tiny{±1.42} & 0.27\tiny{±0.06} & 0.01\tiny{±0.00} & 0.31\tiny{±0.01} & 0.74\tiny{±0.01} & 15.91\tiny{±0.75} & 0.26\tiny{±0.04} & \underline{0.01\tiny{±0.00}} & 0.20\tiny{±0.01} & 0.76\tiny{±0.01} & 21.52\tiny{±4.13} & 0.35\tiny{±0.12} & 0.00\tiny{±0.00} & 0.14\tiny{±0.02} & 0.76\tiny{±0.01} & 22.41\tiny{±1.31} & 0.34\tiny{±0.14} \\

\rowcolor{gray!18}\doublerulesepcolor{gray!18}
\multicolumn{1}{>{\columncolor{gray!18}[\tabcolsep][\tabcolsep]\centering\arraybackslash}m{2.22cm}||}{TarPro$_{\text{\tiny (AAAI'26)}}$}
& 0.01\tiny{±0.00} & 0.28\tiny{±0.03} & 0.69\tiny{±0.01} & \underline{20.31\tiny{±0.92}} & \underline{0.43\tiny{±0.08}} & 0.01\tiny{±0.00} & 0.32\tiny{±0.04} & 0.76\tiny{±0.01} & 15.14\tiny{±1.17} & 0.19\tiny{±0.07} & 0.00\tiny{±0.00} & 0.11\tiny{±0.01} & 0.79\tiny{±0.01} & 18.62\tiny{±2.89} & 0.29\tiny{±0.01} & 0.01\tiny{±0.01} & 0.18\tiny{±0.03} & 0.75\tiny{±0.01} & 24.70\tiny{±0.74} & 0.34\tiny{±0.08} \\

\doublerulesepcolor{white}
\multicolumn{1}{>{\centering\arraybackslash}m{2.22cm}||}{DiffVax$_{\text{\tiny (ICLR'26)}}$}
& \underline{0.02\tiny{±0.01}} & \underline{0.08\tiny{±0.01}} & 0.76\tiny{±0.01} & 9.34\tiny{±1.10} & 0.34\tiny{±0.01} & \underline{0.02\tiny{±0.02}} & \underline{0.15\tiny{±0.01}} & 0.76\tiny{±0.02} & 13.37\tiny{±1.29} & 0.41\tiny{±0.09} & 0.00\tiny{±0.00} & 0.11\tiny{±0.01} & 0.78\tiny{±0.02} & 17.43\tiny{±1.24} & 0.29\tiny{±0.03} & 0.00\tiny{±0.00} & 0.14\tiny{±0.01} & 0.77\tiny{±0.01} & \underline{27.50\tiny{±1.30}} & 0.39\tiny{±0.10} \\
\rowcolor{yellow!18}\doublerulesepcolor{yellow!18}
\multicolumn{1}{>{\columncolor{yellow!18}[\tabcolsep][\tabcolsep]\centering\arraybackslash}m{2.22cm}||}{\texttt{\textbf{DIAMOND}}$_{\text{\tiny \textbf{(Ours)}}}$}
& \textbf{0.06\tiny{±0.00}} & \textbf{0.05\tiny{±0.02}} & \textbf{0.59\tiny{±0.08}} & \textbf{24.28\tiny{±0.58}} & \textbf{0.99\tiny{±0.01}} & \textbf{0.06\tiny{±0.01}} & \textbf{0.10\tiny{±0.02}} & \textbf{0.65\tiny{±0.01}} & \textbf{23.23\tiny{±2.70}} & \textbf{0.98\tiny{±0.02}} & \textbf{0.15\tiny{±0.02}} & \textbf{0.04\tiny{±0.01}} & 0.76\tiny{±0.01} & \textbf{38.70\tiny{±1.05}} & \textbf{0.98\tiny{±0.04}} & \textbf{0.15\tiny{±0.04}} & \textbf{0.09\tiny{±0.02}} & \textbf{0.73\tiny{±0.01}} & \textbf{37.56\tiny{±2.02}} & \textbf{0.99\tiny{±0.01}} \\
\Xhline{1.8pt}
\end{tabular}
}
 } } \end{table*}

\begin{table}[t]
\centering
\caption{ \textbf{Background    inpainting evaluation.} Comparison of baselines using DreamBooth fine-tuning scheme.}
\label{tab:background}
\setlength{\tabcolsep}{5pt}
\renewcommand{\arraystretch}{1.08}
\resizebox{0.99\linewidth}{!}{
\begin{tabular}{l|ccc|ccc}
\toprule[1.8pt]
\textbf{Models} 
& \multicolumn{3}{c|}{\textbf{Stable Diffusion v1.5 inpainting}}
& \multicolumn{3}{c}{\textbf{Stable Diffusion v2 inpainting}} \\
\midrule
\textbf{Metrics} 
& \textbf{DINO-Sim} ($\downarrow$) 
& \textbf{CLIP-I} ($\downarrow$) 
& \textbf{BRISQUE} ($\uparrow$)
& \textbf{DINO-Sim} ($\downarrow$) 
& \textbf{CLIP-I} ($\downarrow$) 
& \textbf{BRISQUE} ($\uparrow$) \\
\midrule
Clean baseline 
& 0.210 & 0.672 & 7.979
& 0.262 & 0.676 & 9.485 \\
Anti-DB 
& 0.229 & 0.663 & 11.416
& 0.196 & 0.628 & 13.096 \\
MYOPIA 
& 0.241 & 0.694 & 8.340
& 0.208 & 0.664 & 11.316 \\
TarPro 
& 0.207 & 0.677 & 8.143
& 0.183 & 0.649 & 12.937 \\
DiffVax 
& 0.186 & 0.648 & 8.197
& 0.198 & 0.624 & 10.325 \\
\rowcolor{yellow!12}
\texttt{\textbf{DIAMOND}}$_{\text{\scriptsize \textbf{(Ours)}}}$
& \textbf{0.119} & \textbf{0.627} & \textbf{14.952}
& \textbf{0.082} & \textbf{0.582} & \textbf{13.120} \\
\bottomrule[1.8pt]
\end{tabular}
}
\end{table}

\section{Experiments}
\subsection{Experimental Details}
\noindent\textbf{Experimental setup.}
Diffusion inpainting models include
 Stable Diffusion v1.5 Inpainting~\cite{rombach2022high}, v2 Inpainting~\cite{sd2community2022inpainting},
Kandinsky 2.2 Inpainting~\cite{razzhigaev2023kandinsky},
FLUX.1 Fill~\cite{blackforestlabs2024fluxfill},
and PowerPaint~\cite{zhuang2024task}, with   datasets CelebA-HQ~\cite{karras2018progressive} and VGGFace2~\cite{cao2018vggface2}, and DreamBooth~\cite{ruiz2023dreambooth} \& Textual Inversion~\cite{gal2023image} as personalized fine-tuning (using  $N$=4  protected images  and   200 prior class images). 
For challenging setting,  three   prompts ($\mathcal{P}_1$="A photo of \textit{sks} person", $\mathcal{P}_2$="A DSLR portrait of \textit{sks} person", and $\mathcal{P}_3$="A cinematic photograph of \textit{sks} person") and foreground  \& background masks are evaluated.     
The hyperparameters   $\lambda_{le}$, $\lambda_{da}$,  $\lambda_{sd}$, $\lambda_{cd}$, $K$, and $R$ are set to  1.0, 1.0, 3.0, 1.0, 2, and 10, respectively.

\noindent\textbf{Comparison baselines.} 
Protection baselines include inference-stage protection for diffusion inpainting: PhotoGuard~\cite{salman2023raising}, AdvPaint~\cite{jeon2025advpaint}, TarPro~\cite{shen2026tarpro}, and DiffVax~\cite{ozden2026diffvax}; training-stage protection against personalized T2I diffusion: Anti-DreamBooth~\cite{van2023anti}, Glaze~\cite{shan2023glaze}, MetaCloak~\cite{liu2024metacloak}, MYOPIA~\cite{wu2025myopia}, and ACE~\cite{zheng2025targeted};  a classical UE  for   classification: EM~\cite{unl}. 
Following previous works, all $\ell_{\infty}$-norm budgets are set to   $16/255$.

\begin{figure}[t]
    \centering
    \includegraphics[width=1\linewidth]{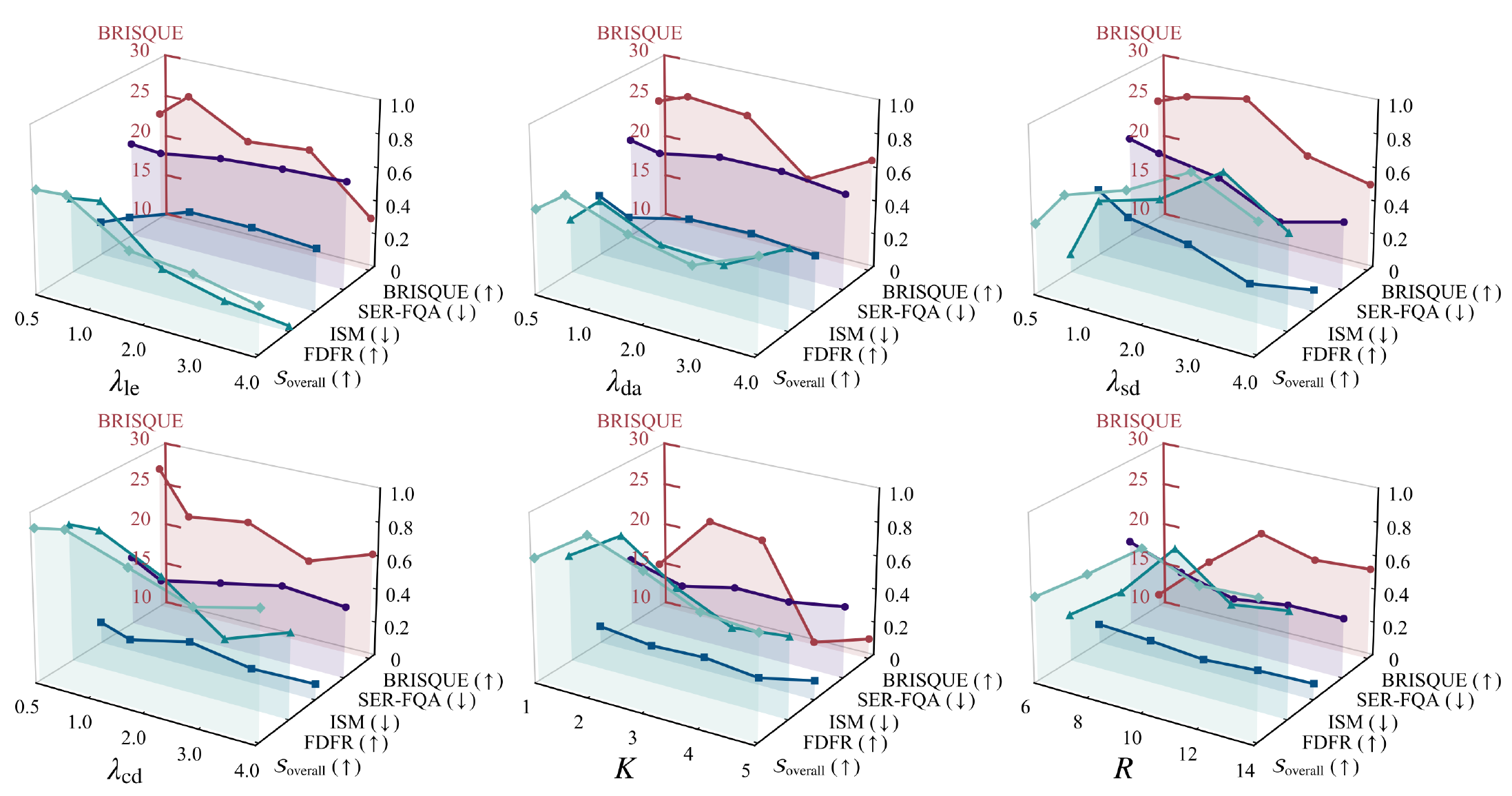}
    \caption{\textbf{Hyper-parameter sensitivity analysis.} Impact of the hyperparameters $\lambda_{le}$, $\lambda_{da}$, $\lambda_{sd}$, $\lambda_{cd}$, $K$, and $R$ on five evaluation metrics of \texttt{DIAMOND} on the CelebA-HQ dataset.}
    \label{fig:ablations_hyper}
\end{figure}

\noindent\textbf{Evaluation metrics.} 
Following previous works~\cite{van2023anti,wu2025myopia},  we evaluate protection effectiveness using the \textit{face detection failure rate} (FDFR), \textit{identity score matching} (ISM), \textit{SER-FIQ face quality assessment score} (SER-FQA), and \textit{blind/referenceless image spatial quality evaluator} (BRISQUE),  and the aggregate score $\mathcal{S}_{\mathrm{overall}}$, which provides an aggregate measure on the four metrics above. It is computed as $\mathcal{S}_{\mathrm{overall}}= \frac{1}{4} (\mathcal{S}_{\mathrm{FDFR}} + \mathcal{S}_{\mathrm{ISM}} + \mathcal{S}_{\mathrm{SER\mbox{-}FQA}} + \mathcal{S}_{\mathrm{BRISQUE}})$, where each component score is obtained by normalizing the corresponding metric relative to the clean baseline.   
For background inpainting,  we use DINO-Sim, CLIP-I, and BRISQUE, where   
DINO-Sim and CLIP-I measure visual and semantic similarity, respectively.  
Five masks of varying shapes are applied to test samples.

\subsection{Comparison and Transferability  Study} 
\textbf{Comparison.} As demonstrated in~\cref{tab:main}, compared to 10 SOTA baselines, \texttt{DIAMOND} achieves the best overall performance on CelebA-HQ and VGGFace2 under DreamBooth and Textual Inversion, with Stable Diffusion v1.5, v2 inpainting (U-Net), and FLUX.1 Fill (DiT), with results reported as the mean and standard deviation over three random seeds $42$, $1234$, and $2026$. 
~\cref{tab:background} further validates its effectiveness in background personalized inpainting, where \texttt{DIAMOND}  obtains the lowest DINO-Sim, CLIP-I and the highest BRISQUE, showing that it disrupts background concept   and degrades perceptual quality. 
Furthermore,  ~\cref{tab:diverse-prompts} reveals that the advantage remains stable under diverse prompt settings, as \texttt{DIAMOND}  maintains the highest overall scores.    
In terms of clean-UE visual quality (PSNR/SSIM/LPIPS), \texttt{DIAMOND} achieves 29.46/0.63/0.44, consistently outperforming PhotoGuard (27.43/0.59/0.46) while remaining comparable to TarPro (30.09/0.63/0.38).

\begin{figure}[t]
    \centering
\includegraphics[width=0.98\linewidth]{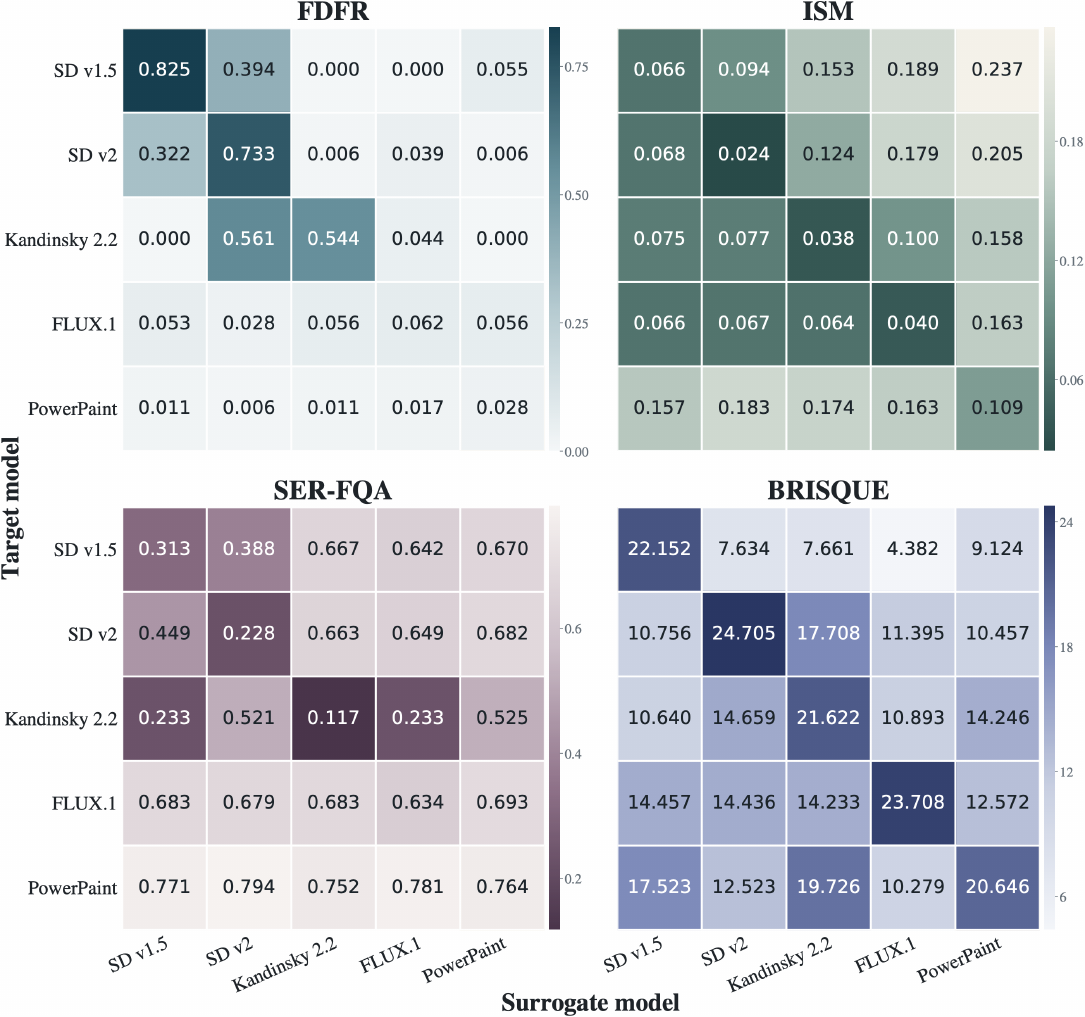}
    \caption{\textbf{Transferability study} on \texttt{DIAMOND} with 5  diffusion inpainting    (covering U-Net and DiT)  on CelebA-HQ. }
    \label{fig:transferability_study}
\end{figure}

\noindent\textbf{Transferability.} \cref{fig:transferability_study} evaluates \texttt{DIAMOND} across 5 surrogate and target models. The best effect generally appears when the surrogate and target models are identical, while   cross-model settings still achieve effective protection. Transferability is stronger among structurally similar models and decreases across more heterogeneous architectures, indicating that architectural similarity affects model generalization.

\subsection{Ablation and Hyper-parameter Study}

\noindent\textbf{Module ablation analysis.}
As shown in~\cref{tab:module_ablation}, we ablate five key components of \texttt{DIAMOND}, including $\mathcal{J}_{le}$,  $\mathcal{J}_{da}$,  $\mathcal{J}_{sd}$,   $\mathcal{J}_{cd}$, and \textit{curriculum stochastic mask adaptation} (CSMA). 
Removing any component leads to a clear performance drop, verifying the necessity of their joint optimization. 
Meanwhile, variants using only partial modules show worse performance, suggesting that partial modules are insufficient to consistently suppress personalized diffusion inpainting.

\noindent\textbf{Hyper-parameter analysis.}
As demonstrated in~\cref{fig:ablations_hyper}, we report the performance of \texttt{DIAMOND} under different settings of $\lambda_{le}$, $\lambda_{da}$, $\lambda_{sd}$, $\lambda_{cd}$, $K$, and $R$. Based on this sensitivity analysis, we set them to 1.0, 1.0, 3.0, 1.0, 2, and 10, respectively, as this provides a favorable trade-off across metrics. Overly small or large values weaken the overall protection, indicating that each loss term should be properly balanced to optimize. In addition, increasing $K$ and $R$ improves mask diversity and optimization coverage, but excessive values bring limited gains and may reduce optimization stability.

\definecolor{tablebluegray}{RGB}{235,240,247}

\begin{table}[t]
\centering
\tiny
\setlength{\tabcolsep}{2.1pt}
\renewcommand{\arraystretch}{1.06}
\caption{\textbf{Ablation study} on modules of \texttt{DIAMOND} with CelebA-HQ on Stable Diffusion v1.5 inpainting model.}
\label{tab:module_ablation}
\scalebox{0.9}{
\begin{tabular}{
>{\centering\arraybackslash}m{0.82cm}
|
>{\centering\arraybackslash}m{0.45cm}
|
>{\centering\arraybackslash}m{0.45cm}
>{\centering\arraybackslash}m{0.45cm}
>{\centering\arraybackslash}m{0.45cm}
>{\centering\arraybackslash}m{0.45cm}
>{\centering\arraybackslash}m{0.55cm}
|
>{\centering\arraybackslash}m{0.68cm}
>{\centering\arraybackslash}m{0.62cm}
>{\centering\arraybackslash}m{0.78cm}
>{\centering\arraybackslash}m{0.88cm}
>{\centering\arraybackslash}m{0.98cm}
}
\toprule[1.3pt]
\cellcolor{tablebluegray}\textbf{Ablation}
& \cellcolor{tablebluegray}\textbf{Num.}
& \cellcolor{tablebluegray}$\bm{\mathcal{J}}_{\mathrm{le}}$
& \cellcolor{tablebluegray}$\bm{\mathcal{J}}_{\mathrm{da}}$
& \cellcolor{tablebluegray}$\bm{\mathcal{J}}_{\mathrm{sd}}$
& \cellcolor{tablebluegray}$\bm{\mathcal{J}}_{\mathrm{cd}}$
& \cellcolor{tablebluegray}\textbf{CSMA}
& \cellcolor{tablebluegray}\textbf{FDFR$\uparrow$}
& \cellcolor{tablebluegray}\textbf{ISM$\downarrow$}
& \cellcolor{tablebluegray}\makecell[c]{\textbf{SER-}\\\textbf{FQA$\downarrow$}}
& \cellcolor{tablebluegray}\makecell[c]{\textbf{BRIS-}\\\textbf{QUE$\uparrow$}}
& \cellcolor{tablebluegray}\makecell[c]{$\bm{\mathcal{S}}_{\mathrm{overall}}$} \\
\midrule[0.9pt]

\multirow{4}{*}{\makecell{Multi\\module}}
& \blackcircled{1}
& 
& 
& \ding{51}
& \ding{51}
& \ding{51}
& 0.350
& 0.208
& 0.510
& 6.572
& 0.424 \\

& \blackcircled{2}
& \ding{51}
& \ding{51}
&
&
& \ding{51}
& 0.072
& 0.506
& 0.658
& 12.960
& 0.182 \\

& \blackcircled{3}
& \ding{51}
&
& \ding{51}
& \ding{51}
&
& 0.278
& 0.098
& 0.481
& 6.124
& 0.467 \\

& \blackcircled{4}
& \ding{51}
& \ding{51}
&
&
&
& 0.017
& 0.535
& 0.703
& 8.842
& 0.077 \\

\midrule[0.9pt]

\multirow{5}{*}{\makecell{Single\\module}}
& \blackcircled{5}
&
& \ding{51}
& \ding{51}
& \ding{51}
& \ding{51}
& 0.439
& 0.071
& 0.507
& 12.109
& 0.633 \\

& \blackcircled{6}
& \ding{51}
&
& \ding{51}
& \ding{51}
& \ding{51}
& 0.472
& 0.077
& 0.437
& 12.243
& 0.581 \\

& \blackcircled{7}
& \ding{51}
& \ding{51}
&
& \ding{51}
& \ding{51}
& 0.422
& 0.076
& 0.368
& 7.795
& 0.609 \\

& \blackcircled{8}
& \ding{51}
& \ding{51}
& \ding{51}
&
& \ding{51}
& 0.367
& 0.125
& 0.493
& 14.054
& 0.565 \\

& \blackcircled{9}
& \ding{51}
& \ding{51}
& \ding{51}
& \ding{51}
&
& 0.439
& 0.098
& 0.429
& 10.069
& 0.593 \\

\midrule[0.9pt]

\cellcolor{tablebluegray}\textbf{\texttt{DIAMOND}}
& \cellcolor{tablebluegray}\blackcircled{10}
& \cellcolor{tablebluegray}\ding{51}
& \cellcolor{tablebluegray}\ding{51}
& \cellcolor{tablebluegray}\ding{51}
& \cellcolor{tablebluegray}\ding{51}
& \cellcolor{tablebluegray}\ding{51}
& \cellcolor{tablebluegray}\textbf{0.825}
& \cellcolor{tablebluegray}\textbf{0.066}
& \cellcolor{tablebluegray}\textbf{0.313}
& \cellcolor{tablebluegray}\textbf{22.152}
& \cellcolor{tablebluegray}\textbf{0.933} \\

\bottomrule[1.3pt]
\end{tabular}
}
\end{table}


\begin{figure}[t]
    \centering
    \includegraphics[width=1\linewidth]{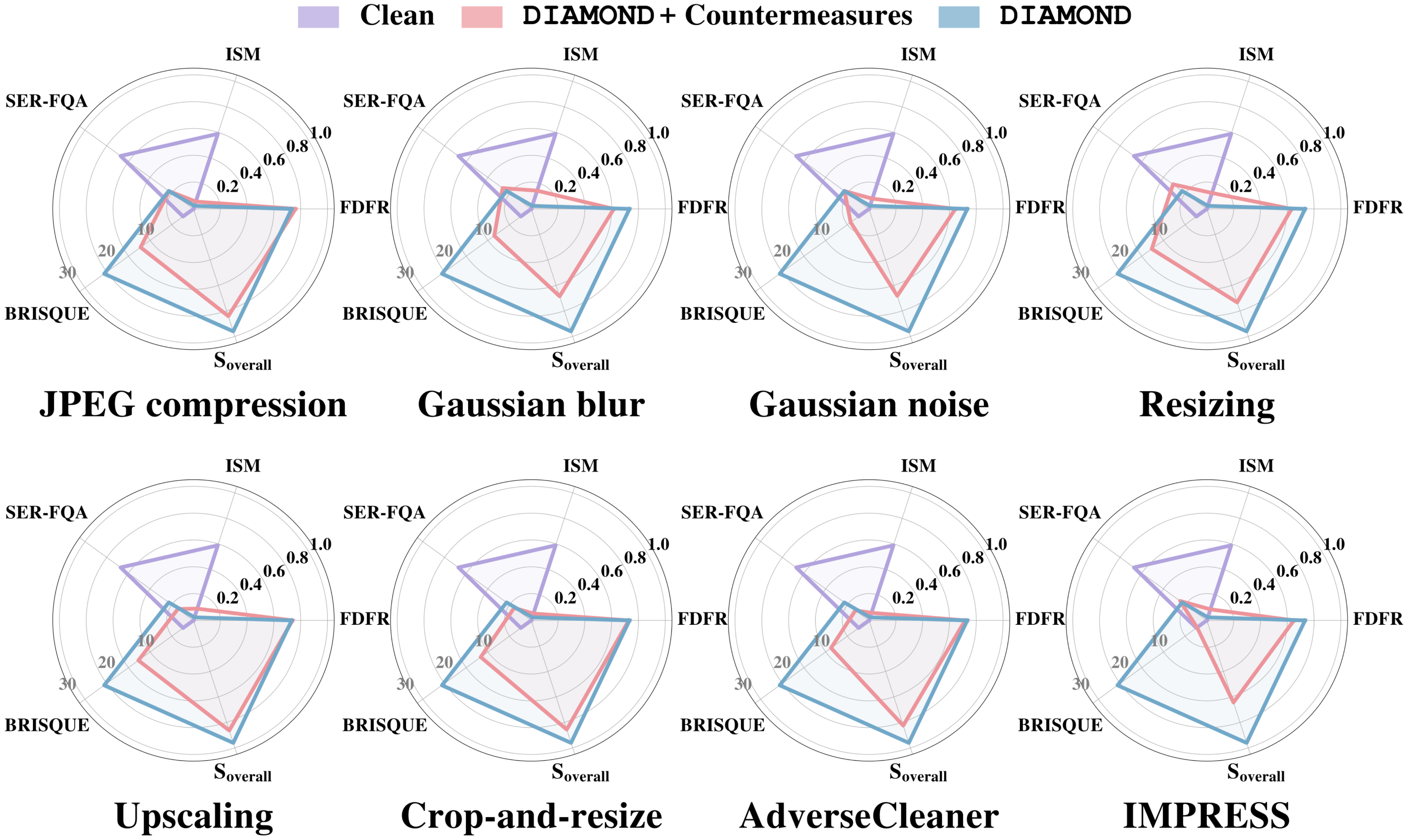}
    \caption{\textbf{Robustness study}. Performance of eight countermeasures against \texttt{DIAMOND} on CelebA-HQ dataset.}
    \label{fig:robust-study}
\end{figure}

\subsection{Robustness Study}
Following previous works~\cite{van2023anti,jeon2025advpaint,shen2026tarpro}, 
we evaluate the robustness of \texttt{DIAMOND} under common post-processing transformations, including JPEG compression (quality factor = 75), Gaussian blur (kernel size =3), Gaussian noise (noise strength = 0.05), resizing (resize ratio = 0.875), upscaling (noise level = 20), crop-and-resize (crop ratio = 0.9), and perturbation purification, including AdverseCleaner~\cite{zhang2023adversecleaner} (bilateral iterations = 64) and IMPRESS~\cite{cao2023impress} (LPIPS threshold =0.1).
As shown in~\cref{fig:robust-study}, although these countermeasures partially weaken the protected images, \texttt{DIAMOND} still maintains clear advantages over the clean baseline.

\begin{table}[t]
\centering
\caption{\textbf{Effect of diverse mask  strategies}, comparing random sampling and  permutations of the three-stage curriculum (\textbf{G}: Global, \textbf{S}: Subject, \textbf{L}: Local).}
\label{tab:mask_curriculum}
\footnotesize
\setlength{\tabcolsep}{3.5pt}
\resizebox{\linewidth}{!}{%
\begin{tabular}{l|ccccc}
\toprule[1.2pt]
\textbf{Strategy} & \textbf{FDFR} & \textbf{ISM} & \textbf{SER-FQA} & \textbf{BRISQUE} & $\mathbf{S}_{\text{overall}}$ \\
\midrule
Random & 0.44 & 0.10 & 0.43 & 10.07 & 0.59 \\
L\,$\to$\,S\,$\to$\,G & 0.68 & 0.11 & 0.41 & 18.05 & 0.76 \\
L\,$\to$\,G\,$\to$\,S & 0.54 & 0.15 & 0.47 & 14.36 & 0.62 \\
S\,$\to$\,L\,$\to$\,G & 0.58 & 0.17 & 0.42 & 17.25 & 0.69 \\
S\,$\to$\,G\,$\to$\,L & 0.58 & 0.14 & 0.39 & 19.14 & 0.74 \\
G\,$\to$\,L\,$\to$\,S & 0.59 & 0.13 & 0.40 & 17.83 & 0.73 \\
\midrule
\textbf{Ours (G\,$\to$\,S\,$\to$\,L)} & \textbf{0.79} & \textbf{0.08} & \textbf{0.34} & \textbf{20.73} & \textbf{0.93} \\
\bottomrule[1.2pt]
\end{tabular}%
}
\end{table}

\subsection{Curriculum Mask Study}
\label{sec:curriculum_mask_study}
We compare random sampling and six permutations of the global, subject, and local stages in \cref{tab:mask_curriculum}. 
Random sampling performs worst overall, since switching arbitrarily between dense global and sparse local masks introduces conflicting gradients and hinders convergence. Among all permutations, our coarse-to-fine schedule achieves the best results across metrics. Intuitively, \textit{G} first provides stable gradients to establish a coherent direction, \textit{S} then concentrates updates on coherent subject-identity disruption, and \textit{L} finally improves fine-grained effect while preserving established direction.

\section{Conclusion, Limitation, and Future Work}
This paper presents \texttt{DIAMOND}, a UE defense for preventing unauthorized  inpainting. 
Unlike existing schemes that target T2I  or inference inpainting, \texttt{DIAMOND} protects training-stage personalized inpainting.  
It disrupts critical pathways from latent encoding, denoising prediction, and attention grounding, and further adapts perturbations to  masks. 
Extensive experiments on diverse datasets, prompts, and masks show that \texttt{DIAMOND} outperforms 10 SOTA baselines.   
A limitation is that the current design  does not  consider broader personalized concepts, \eg,  objects and styles. Future work will investigate how to make \texttt{DIAMOND} more generalizable.

{
\small 
\bibliography{aaai2027}
}

\end{document}